\documentclass[conference]{IEEEtran}
\IEEEoverridecommandlockouts

\usepackage{cite}
\usepackage{amsmath,amssymb,amsfonts}
\usepackage{algorithmic}
\usepackage{graphicx}
\usepackage{textcomp}
\usepackage{xcolor}
\usepackage{tabularx}
\usepackage{float}

\graphicspath{{figures/}}
\usepackage[colorlinks=true,linkcolor=blue,citecolor=blue,urlcolor=blue]{hyperref}

\def\BibTeX{{\rm B\kern-.05em{\sc i\kern-.025em b}\kern-.08em
    T\kern-.1667em\lower.7ex\hbox{E}\kern-.125emX}}
\begin{document}

\title{Machine Learning-Based Physics-Guided Spectral Fusion for Glacier Detection Using Landsat-8 Imagery}

\author{

\IEEEauthorblockN{1\textsuperscript{st} Nafisah Nubah\textsuperscript{\dag}\thanks{\textsuperscript{\dag}Equal contribution (co-first authorship).}}
\IEEEauthorblockA{\textit{Faculty of Computer Science} \\
\textit{Dalhousie University}\\
NS, Canada}
\and
\IEEEauthorblockN{1\textsuperscript{st} Rafat Hossain\textsuperscript{\dag}}
\IEEEauthorblockA{\textit{Faculty of Computer Science} \\
\textit{Dalhousie University}\\
NS, Canada }
\and
\IEEEauthorblockN{2\textsuperscript{nd} Jegopsn Metallic\textsuperscript{\ddag}\thanks{\textsuperscript{\ddag}Equal contribution (co-second authorship).}}
\IEEEauthorblockA{\textit{Faculty of Computer Science} \\
\textit{Dalhousie University}\\
NS, Canada }

\and
\IEEEauthorblockN{2\textsuperscript{nd} Dilmil Singh Soach\textsuperscript{\ddag}}
\IEEEauthorblockA{\textit{Faculty of Computer Science} \\
\textit{Dalhousie University}\\
NS, Canada }
\and

\IEEEauthorblockN{3\textsuperscript{rd} Mohammed Hamdule}
\IEEEauthorblockA{\textit{Faculty of Computer Science} \\
\textit{Dalhousie University}\\
NS, Canada}

\and
\IEEEauthorblockN{4\textsuperscript{th} Jayvirsinh Raj}
\IEEEauthorblockA{\textit{Faculty of Computer Science} \\
\textit{Dalhousie University}\\
NS, Canada }

\and
\IEEEauthorblockN{5\textsuperscript{th}Nima Ahmadian
 }
\IEEEauthorblockA{\textit{Faculty of Computer Science} \\
\textit{Memorial University}\\
NL, Canada }

\and
\IEEEauthorblockN{6\textsuperscript{th} Sormeh Serpoosh}
\IEEEauthorblockA{\textit{Faculty of Computer Science} \\
\textit{Memorial University}\\
NL, Canada }

\and
\IEEEauthorblockN{7\textsuperscript{th} Matthew
Hamilton}
\IEEEauthorblockA{\textit{Faculty of Computer Science} \\
\textit{Memorial University}\\
NL, Canada }
\and
\IEEEauthorblockN{8\textsuperscript{th} Evangelos Milios}
\IEEEauthorblockA{\textit{Faculty of Computer Science} \\
\textit{Dalhousie University}\\
NS, Canada }

\and
\IEEEauthorblockN{9\textsuperscript{th} Gabriel Spadon}
\IEEEauthorblockA{\textit{Faculty of Computer Science} \\
\textit{Dalhousie University}\\
NS, Canada }

\and
\IEEEauthorblockN{10\textsuperscript{th} Zahra Sadeghi\textsuperscript{*}\thanks{\textsuperscript{*}Corresponding author: zahras@dal.ca}}
\IEEEauthorblockA{\textit{Faculty of Computer Science} \\
\textit{Dalhousie University}\\
NS, Canada
}
}

\maketitle

\begin{abstract}
Monitoring glaciers in polar regions is essential for understanding cryosphere dynamics and sea-level rise. However, satellite-based glacier segmentation remains challenging because of seasonal variation, atmospheric effects, and spectral similarities between glacier ice and other land-cover types. Progress is also limited by the scarcity of large annotated datasets representing heterogeneous polar environments. We propose a physics-informed spectral-fusion method for glacier segmentation. It incorporates Autonomous Spectral Index Fusion Selection (ASFS), which evaluates candidate spectral-index combinations to identify an effective fusion for distinguishing glacier from non-glacier surfaces. On held-out Greenland spatial blocks, the method achieves 0.786 precision and 0.894 recall; its predicted glacier-positive proportion (2.73\%) is close to the 2.40\% ice proportion in the Greenland Ice Mapping Project (GIMP) reference. It also achieves an F1 score of 0.881 on the expert-annotated DL4GAM Alpine test set. We apply the method to Landsat 8 imagery over West Greenland to generate the Greenland Glacier Physics-Informed Pseudo-Labeled Dataset (GG-PILD). The dataset contains 40,836 patches of 256 x 256 pixels from summer and winter composites for 2015 and 2020. Each patch includes a binary glacier pseudo-label, a continuous fusion score, and a valid-data mask. To assess the annotations' utility, we train UNet and SegFormer models, which achieve F1 scores of 0.991 and 0.955, respectively, against fusion-derived labels on held-out summer patches. These results demonstrate the method's potential for large-scale automated glacier annotation and the utility of its pseudo-labels for downstream segmentation. The code is publicly available.\footnote{\url{https://github.com/zahsa/Glacier}}

\end{abstract}


\section{Introduction}

Glacier detection from satellite imagery enables remote monitoring of polar environments that are otherwise impractical and expensive to survey in the field. As glaciers melt, the freshwater they release alters ocean salinity, density, and circulation and contributes to global sea-level rise, making glacier cover an essential variable for understanding cryosphere dynamics and their downstream impacts on ocean systems. Satellite remote sensing provides the consistent, large-scale, and frequent observations needed for this task, and remote sensing indices have become a fundamental tool for large-scale cryosphere monitoring and glacier mapping~\cite{aberle2025automated}.

Spectral indexing was selected because it transforms physically meaningful reflectance contrasts between a small number of bands into compact pixel-wise features. These features enhance the spectral response of a target surface while reducing the amount of raw multispectral information that must be processed. Spectral indices are therefore computationally inexpensive, reproducible, and interpretable because their outputs remain directly connected to the reflectance behavior of the selected bands. More broadly, spectral-index optimization has been shown to reduce redundant spectral information and improve model stability and generalization relative to using high-dimensional spectral inputs directly~\cite{zhang2025spectral}.  These properties are particularly important for large-scale Arctic monitoring. Field-based mapping is constrained by remoteness, cost, safety, persistent cloud cover, variable weather, and short seasonal observation windows. At the same time, producing dense expert annotations for extensive remote-sensing archives requires substantial time and specialized labor. Aryal et al.\ showed that spectral indices are well suited to such settings because they can be calculated directly from commonly available multispectral bands and used for semi-automated Arctic surface mapping~\cite{aryal2021semi}. In their Arctic shoreline study, water indices achieved segmentation performance close to supervised machine-learning approaches, demonstrating that physically defined indices can provide a competitive and substantially less annotation-intensive baseline for a constrained binary-mapping task.  For the present study, spectral indexing consequently provides three benefits. First, it enables efficient pixel-level analysis of large Landsat~8 collections without requiring a densely annotated training dataset. Second, it provides a scalable mechanism for generating pseudo-labels for thousands of image patches, which would be impractical to delineate manually. Third, the approach is computationally lightweight in a way that matters operationally: each index requires only a handful of arithmetic operations per pixel on bands that are already present in the product, with no training phase, no GPU, and no annotated examples. Generating labels for the full archive is therefore an inexpensive raster pass rather than an inference workload, which makes the method practical for large-scale or resource-constrained deployment where a learned detector would be prohibitive.

Nevertheless, computational simplicity does not guarantee robustness across heterogeneous Arctic surfaces. Aryal et al.\ found that the performance of individual water indices was strongly dependent on threshold selection~\cite{aryal2021semi}, while fixed spectral formulations can remain sensitive to background and environmental variation~\cite{zhang2025spectral}. These limitations motivate evaluating complementary indices, rather than assuming that one index and one threshold will transfer reliably across snow, glacier ice, water, shadow, debris, and mixed terrain. Existing indices for snow and ice detection, most notably the Normalized Difference Snow Index (NDSI), are widely used but have a limited ability to distinguish snow from spectrally similar surfaces such as water and shadowed terrain. In the scenes evaluated in this study, these indices exhibited complementary failure modes. NDSI retained high snow sensitivity but produced false detections over open water, blue-green meltwater, and topographic shadow, producing high false-positive rates that undermine the reliability of large-scale polar monitoring. Other indices address some of these failure modes but introduce their own: the Automated Glacier Extraction Index (AGEI) is largely insensitive to blue-green meltwater and suppresses water false positives, yet it still misclassifies some shadowed and mixed surfaces, while the Adjusted Normalized Difference Snow Index (ANDSI) improves the separation of snow and ice from shadowed terrain but tends to be conservative and can miss genuine snow. No single index simultaneously handles open water, shadow, and mixed terrain, which motivates combining complementary indices so that the strengths of one compensate for the weaknesses of another.

This work addresses the absence of a robust, accurate, and computationally lightweight detection framework that can discriminate glacier cover from spectrally confounding surfaces such as water bodies and shadowed regions. A further challenge is the limited availability of large, expert-annotated image-mask datasets covering heterogeneous Arctic conditions, which limits the development and benchmarking of supervised models. To address these gaps, we propose a physics-informed spectral-fusion framework that combines complementary snow- and glacier-related spectral indices through weighted fusion and converts the resulting normalized response into a binary glacier-detection mask. These masks serve as pseudo-labels for a large Landsat~8 dataset, whose internal consistency is then verified by training deep learning-based segmentation models to reproduce them.

Landsat~8 is well suited to this task: it provides openly available, consistently calibrated surface-reflectance imagery at 30~m spatial resolution, and carries the green, near-infrared, and shortwave-infrared bands that snow and glacier indices require. The contributions of this study are fourfold.

\begin{itemize}
\item \textbf{A physics-informed spectral-fusion algorithm for glacier segmentation.}
We propose a glacier segmentation algorithm that integrates complementary spectral indices under physically motivated reflectance constraints. The algorithm incorporates Autonomous Spectral-Index Fusion Selection (ASFS), which automatically evaluates candidate spectral-index combinations and identifies the most suitable fusion for distinguishing glacier from non-glacier surfaces. The approach uses labeled reference datasets for calibration while eliminating the need for new manual annotations for individual target images.

\item \textbf{An automated annotation framework for large-scale glacier mapping.}
We apply the proposed segmentation algorithm as an annotation framework to generate glacier pseudo-labels from Landsat~8 imagery over West Greenland. The framework produces spatially consistent binary masks, continuous fusion scores, and valid-data masks, enabling the systematic annotation of large volumes of satellite imagery.

\item \textbf{An analysis of spectral-index combinations and cross-domain applicability.} We systematically investigate seven spectral indices and their single- and multi-index combinations using the expert annotations from the Deep Learning for Glacier Area Monitoring (DL4GAM) inventory and the Greenland Ice Mapping Project (GIMP) ice-sheet mask. By combining information from both reference sources, ASFS selects NDSI\,+\,NDWI as the best-performing fusion for Greenland. The resulting formulation assigns a negative weight to NDWI, helping suppress water-related false positives. An alpine-calibrated baseline, Empirical ANDSI--AGEI Labeling (EAL), is shown not to transfer to this polar coastal domain, and both rules are evaluated against GIMP on identical held-out Greenland pixels.

\item \textbf{The Greenland Glacier Physics-Informed Pseudo-Labeled Dataset (GG-PILD)}, a new pseudo-labeled dataset of 40{,}836 labeled Landsat~8 patches over West Greenland, on which we train deep segmentation models to demonstrate that the labels are internally consistent and learnable. These scores measure agreement with the pseudo-labeling rule and do not constitute independent validation of absolute glacier-detection accuracy.
\end{itemize}

The remainder of this paper is organized as follows.
\textbf{Section~\ref{sec:related}} reviews spectral-index methods,
existing glacier datasets, and classical and deep-learning
approaches to glacier segmentation.
\textbf{Section~\ref{sec:methodology}} describes the Landsat~8 dataset
construction process, the individual and combined spectral indices,
the external validation protocol, pseudo-label generation, and the supervised consistency experiments.
\textbf{Section~\ref{sec:results}} presents the comparative index results,  
the external-validation results, and the pseudo-label consistency
analysis.
Finally, \textbf{Section~\ref{sec:conclusion}} summarizes the principal
findings, limitations, and directions for future work.

\section{Related Work}
\label{sec:related}

Glacier detection from remote sensing imagery has traditionally relied on spectral indices because they provide computationally efficient and physically interpretable transformations of multispectral reflectance. In this study, the term \emph{glacier} refers to persistent land ice, including exposed glacier ice and snow-covered glacier surfaces, but excludes seasonal snow outside glacier boundaries and sea ice. These surface types exhibit distinct, although sometimes overlapping, spectral characteristics. Clean snow and glacier ice generally have high reflectance in visible wavelengths and strong absorption in the shortwave-infrared (SWIR) region~\cite{hall1995development}, whereas debris-covered ice can exhibit spectral responses similar to those of surrounding exposed terrain~\cite{xie2021evaluating}. Spectral indices exploit these reflectance characteristics to enhance contrasts between surface types and provide interpretable criteria for glacier delineation. Their physical basis makes them useful for large-scale mapping, particularly where extensive pixel-level annotations are unavailable, although their effectiveness can vary with surface conditions, illumination, and geographical setting~\cite{aryal2021semi,mohammadi2023superiority}.

Spectral indices have been applied to snow-cover mapping, glacier-boundary extraction, surface-water detection, shoreline delineation, seasonal snow monitoring, and the derivation of glaciological indicators. The Normalized Difference Snow Index (NDSI), for example, exploits the contrast between green and SWIR reflectance and has been widely used for regional and global snow-cover mapping~\cite{hall1995development}. The Adjusted Normalized Difference Snow Index (ANDSI) was developed for glacier mapping to improve the separation of snow and glacier ice from spectrally confounding terrain~\cite{mohammadi2023superiority}, while the Automated Glacier Extraction Index (AGEI) combines red, near-infrared, and SWIR information for automated glacier delineation from Landsat imagery~\cite{zhang2019automated}. Spectral-index-based methods have also been used to estimate seasonal snow-covered area and accumulation-area ratio on mountain glaciers~\cite{aberle2025automated}.
Despite their physical interpretability, the selection and calibration of spectral indices often rely on empirical knowledge, predefined thresholds, or region-specific adjustments~\cite{zhang2019automated,aryal2021semi}. Statistical and machine-learning methods have also been used to identify informative spectral features and optimize classification performance~\cite{zhang2025spectral,wang2022snow}. However, systematically evaluating complementary spectral-index combinations for glacier segmentation remains important~\cite{jawak2019objectbased,jawak2019worldview}. The contribution of individual indices and their interactions may vary across environments with different proportions of glacier ice, seasonal snow, open water, and exposed terrain~\cite{jawak2019objectbased,lutz2023supraglacial}. This motivates automated selection strategies that evaluate candidate index combinations and integrate their complementary information into a unified segmentation decision.
Beyond snow and glacier mapping, spectral indices have also been applied to surface-water and shoreline segmentation in Arctic environments. Aryal et al.\ used the Normalized Difference Water Index (NDWI) and Normalized Difference Surface Water Index (NDSWI) to distinguish land from water in very-high-resolution Arctic airborne imagery, comparing their performance with random forest, XGBoost, and a weakly supervised U-Net~\cite{aryal2021semi}. The index-based methods achieved performance comparable to the learning-based approaches for this binary classification task, highlighting the potential of spectral indices as computationally efficient alternatives when extensive training data are unavailable. However, the study also demonstrated that segmentation accuracy was sensitive to threshold selection, with empirically optimized thresholds differing from commonly adopted values. This sensitivity reflects a broader limitation of single-index approaches: although their spectral contrasts have a physical basis, the corresponding numerical thresholds can vary with sensor characteristics, atmospheric conditions, illumination geometry, surface wetness, snow grain size, debris content, and topographic shadow. Consequently, the physical interpretation of an index may remain consistent while its decision threshold transfers poorly across sensors, geographical regions, seasons, and surface conditions.

Several studies have explored combining multiple spectral indices
or complementary spectral features to improve glacier mapping
and surface classification. For example, object-based approaches
have incorporated customized spectral-index ratios to distinguish
different glacier surface facies, while other methods have
combined snow- and water-related indices to improve discrimination
between spectrally similar surfaces~\cite{jawak2019objectbased,jawak2019worldview}. These studies demonstrate
the value of integrating complementary spectral information
rather than relying exclusively on individual indices. However,
the selection of suitable indices and their relative contributions
to a unified glacier-segmentation decision remain important
methodological considerations. In particular, systematic
evaluation of candidate index combinations provides an
opportunity to identify complementary spectral information
for glacier delineation.

The transferability of spectral-based glacier-detection rules is particularly relevant when methods developed in one geographical region are applied to another~\cite{lutz2023supraglacial,aryal2021semi}. Differences in surface composition, topography, illumination, and the spatial distribution of glacier ice, water, and exposed terrain can alter the effectiveness of spectral decision rules~\cite{lutz2023supraglacial,xie2021evaluating}. Furthermore, reference inventories may differ in their spatial coverage and delineation criteria, complicating the direct transfer of calibrated thresholds~\cite{pfeffer2014rgi,howat2014greenland,diaconu2024dl4gam}.
 
The development and application of supervised glacier-segmentation methods are constrained by the limited availability of suitable annotated datasets. Global products such as the Randolph Glacier Inventory (RGI) provide extensive glacier outlines for glacier-change and mass-balance studies~\cite{pfeffer2014rgi}, but these inventories are not directly equivalent to pixel-level datasets pairing multispectral imagery with segmentation masks for model training. Existing annotated datasets are often geographically limited and specific to particular sensors or study regions. For example, DL4GAM provides expert glacier annotations and multimodal imagery from the European Alps~\cite{diaconu2024dl4gam}, but does not capture the environmental and seasonal conditions characteristic of Arctic glacier systems. Producing dense pixel-level annotations is also labor-intensive, requiring substantial time and often expert knowledge to distinguish glaciers from snow, water, debris, and shadow~\cite{aryal2021semi}. As a result, assembling large annotated datasets that represent the diverse surface conditions, seasons, and illumination environments encountered in Arctic regions remains challenging.

This limitation motivates the use of automated annotation approaches to generate scalable training labels from satellite imagery. Pseudo-labeling offers an alternative to manual annotation by generating approximate training labels from existing data, models, or domain-specific rules~\cite{lee2013pseudo}. In remote sensing, spectral thresholds and rule-based classification have been used to provide initial labels when dense annotations are unavailable~\cite{aryal2021semi}. However, the quality of automatically generated labels depends on the reliability of the underlying decision rules and their applicability to different surface conditions~\cite{aryal2021semi,lutz2023supraglacial}. Errors in pseudo-labels may also propagate when they are subsequently used to train deep-learning models~\cite{song2023noisy}. Consequently, automated annotation frameworks require not only scalable label-generation procedures but also mechanisms for representing label confidence and identifying invalid or uncertain predictions~\cite{song2023noisy,lee2013pseudo}.

Although classical computer-vision and deep-learning methods have
achieved considerable success in image segmentation, their effectiveness in remote sensing depends on the ability to capture the spectral and spatial characteristics of the observed surfaces.
Unlike many conventional computer-vision applications, where objects may exhibit distinctive shapes, textures, and visual boundaries, satellite imagery often represents large and heterogeneous land-cover regions with gradual transitions and mixed pixels~\cite{xie2021evaluating}. Glacier surfaces are particularly challenging because clean ice, seasonal snow, debris-covered ice, exposed rock, water, and topographic shadow can exhibit overlapping visual characteristics~\cite{xie2021evaluating,lu2021novel}. Models trained primarily on spatial patterns or appearance may therefore struggle to distinguish these surfaces, particularly when annotated training data are limited or when applied to different geographical and seasonal conditions. Incorporating physically motivated spectral information provides an additional basis for discrimination by exploiting the wavelength-dependent reflectance characteristics of different surface materials~\cite{hall1995development,zhang2025spectral}. This motivates approaches that combine the physical interpretability of spectral indices with systematic fusion strategies to support glacier segmentation.

Classical machine-learning approaches offer greater flexibility than fixed spectral thresholds by learning classification boundaries from multiple spectral bands, indices, and ancillary features. Wang et al.\ investigated supervised snow-cover mapping from Sentinel-2 imagery and reported improved performance of learning-based approaches over conventional rule-based products~\cite{wang2022snow}. Aryal et al.\ compared random forest and XGBoost with spectral-index methods for Arctic land--water segmentation, demonstrating the potential of data-driven classification for distinguishing surface types~\cite{aryal2021semi}. For debris-covered glaciers, Lu et al.\ combined ensemble learning, deep neural networks, Landsat imagery, and elevation information to improve classification~\cite{lu2021novel}. By learning relationships among multiple input features, these methods can capture spectral interactions that are difficult to represent using individual indices or fixed thresholds. However, their
performance depends on the representativeness of the training samples, feature selection, and the spatial and environmental conditions under which the models are developed, potentially limiting their transfer to regions with different surface
characteristics.

Deep-learning methods further extend these capabilities by learning hierarchical spectral and spatial representations from imagery, enabling the extraction of contextual features and more complex boundary patterns. Yu et al.\ proposed an
enhanced U-Net for Landsat~8 snow extraction incorporating cross-scale edge-aware and attention mechanisms~\cite{yu2024snow}, while Yan et al.\ developed a spatial--spectral attention network based on U-Net for glacier classification using Sentinel-2 imagery~\cite{yan2021glacier}. Transformer-based and hybrid transformer--convolutional architectures have also been investigated for regional and global glacier delineation using multisensor imagery~\cite{peng2023automated,maslov2025globally}. These architectures provide greater capacity to model spatial context and complex surface patterns, but their effectiveness remains dependent on training-data quality, input
representations, and model configuration. Their development and application may also involve greater computational and annotation requirements than simpler index-based approaches.

Despite advances in learning-based segmentation, glacier
delineation remains challenging in spectrally heterogeneous
environments. Debris-covered ice may resemble surrounding
rock, while seasonal snow, meltwater, topographic shadow,
and mixed pixels introduce additional ambiguity in surface
classification. Xie et al.\ evaluated deep-learning approaches
for debris-covered glacier mapping and demonstrated the
persistent difficulties associated with these surfaces,
particularly around ambiguous glacier boundaries~\cite{xie2021evaluating}. These challenges arise not only
from the complexity of the segmentation models but also from
the overlapping spectral characteristics and heterogeneous
composition of cryospheric surfaces. Consequently, learning
more complex representations does not necessarily resolve
surface ambiguities, particularly when training data are
limited or do not adequately represent the target environment.

Transformer-based semantic-segmentation architectures offer
an alternative to convolution-only encoders by modeling
spatial dependencies over broader image regions. SegFormer,
for example, combines a hierarchical Mix Transformer encoder
with a lightweight multilayer-perceptron decoder to integrate
multiscale features for dense prediction~\cite{xie2021segformer}. The ability to represent broader
spatial context is potentially useful for glacier segmentation,
where the classification of individual pixels may be ambiguous
due to spectral similarities among ice, snow, water, exposed
rock, and shadow. However, contextual representations alone
do not resolve the limitations associated with training-label
quality or environmental variability. In this study, we use a
SegFormer-based model to assess whether the pseudo-labels
generated by the proposed spectral-fusion framework can
support downstream learning of spatial and contextual
representations. This evaluation examines agreement with
the generated pseudo-labels rather than independent glacier-detection accuracy.

Despite advances in spectral-index-based mapping and
learning-based segmentation, several challenges remain.
Individual spectral indices rely on predefined spectral
contrasts and decision thresholds that may not adequately
distinguish glacier ice from water, exposed terrain, and other
spectrally similar surfaces~\cite{aryal2021semi,zhang2019automated}. Although machine-learning
approaches can learn more complex relationships from multiple
features, their development and application at scale remain
constrained by the availability of representative pixel-level
annotations~\cite{diaconu2024dl4gam}. Furthermore, the transferability of spectral
decision rules and learned representations across geographically
and environmentally distinct regions remains a challenge~\cite{lutz2023supraglacial,xie2021evaluating}.
These limitations motivate an approach that integrates
physically interpretable spectral information through
systematic index selection and weighted fusion, while
reducing reliance on manually annotated target imagery.
In this study, we develop a physics-informed spectral-fusion
algorithm for glacier segmentation and apply it as an
automated annotation framework to generate a large-scale
pseudo-labeled dataset for Greenland.

\section{Methodology}
\label{sec:methodology}
The proposed segmentation method is developed in three stages. Empirical ANDSI--AGEI Labeling (EAL) compares index combinations against the expert annotations of DL4GAM and selects ANDSI\,+\,AGEI (Section~\ref{subsec:fusion}). Autonomous Spectral-Index Fusion Selection (ASFS) re-estimates the fusion from DL4GAM and GIMP supervision pooled together, and selects NDSI\,+\,NDWI (Section~\ref{subsec:pooledfusion}).
A final pseudo-label generation stage applies ASFS to the full Landsat~8 collection, and the resulting labels are used for the supervised consistency experiments (Section~\ref{subsec:experiments}). 

EAL is reported as a baseline: it establishes which spectral contrasts matter and motivates ASFS. The two stages are evaluated and compared directly: Section~\ref{subsec:fusioncompare} scores both rules against the same GIMP reference on identical held-out Greenland pixels. The pseudo-labels distributed with GG-PILD come from ASFS, and the generalization experiments of Section~\ref{subsec:supervised} are trained against them. One earlier consistency check was trained against the EAL labels and is retained for comparison in Appendix~\ref{app:ealbaseline}.

\subsection{Dataset}

To support both the proposed method and the supervised consistency checks reported in Section~\ref{subsec:experiments}, we constructed GG-PILD from Landsat~8 Collection~2 Tier~1 Level-2 Science Product imagery~\cite{landsat8level}. GG-PILD comprises this Landsat~8 collection together with the ASFS pseudo-labels. This section describes the imagery; the pseudo-labels are described in Section~\ref{subsec:pooledfusion}. Landsat~8 was chosen for its open access, its long and radiometrically consistent archive, and its 30~m spatial resolution, which is well suited to pixel-level cryosphere analysis. It also provides the green, near-infrared, and shortwave-infrared surface-reflectance bands (Red, Green, Blue, NIR, SWIR1, and SWIR2) that the NDSI, ANDSI, AGEI, and NDWI indices are computed from.

\begin{figure}[!t]
  \centering
  \includegraphics[width=\columnwidth]{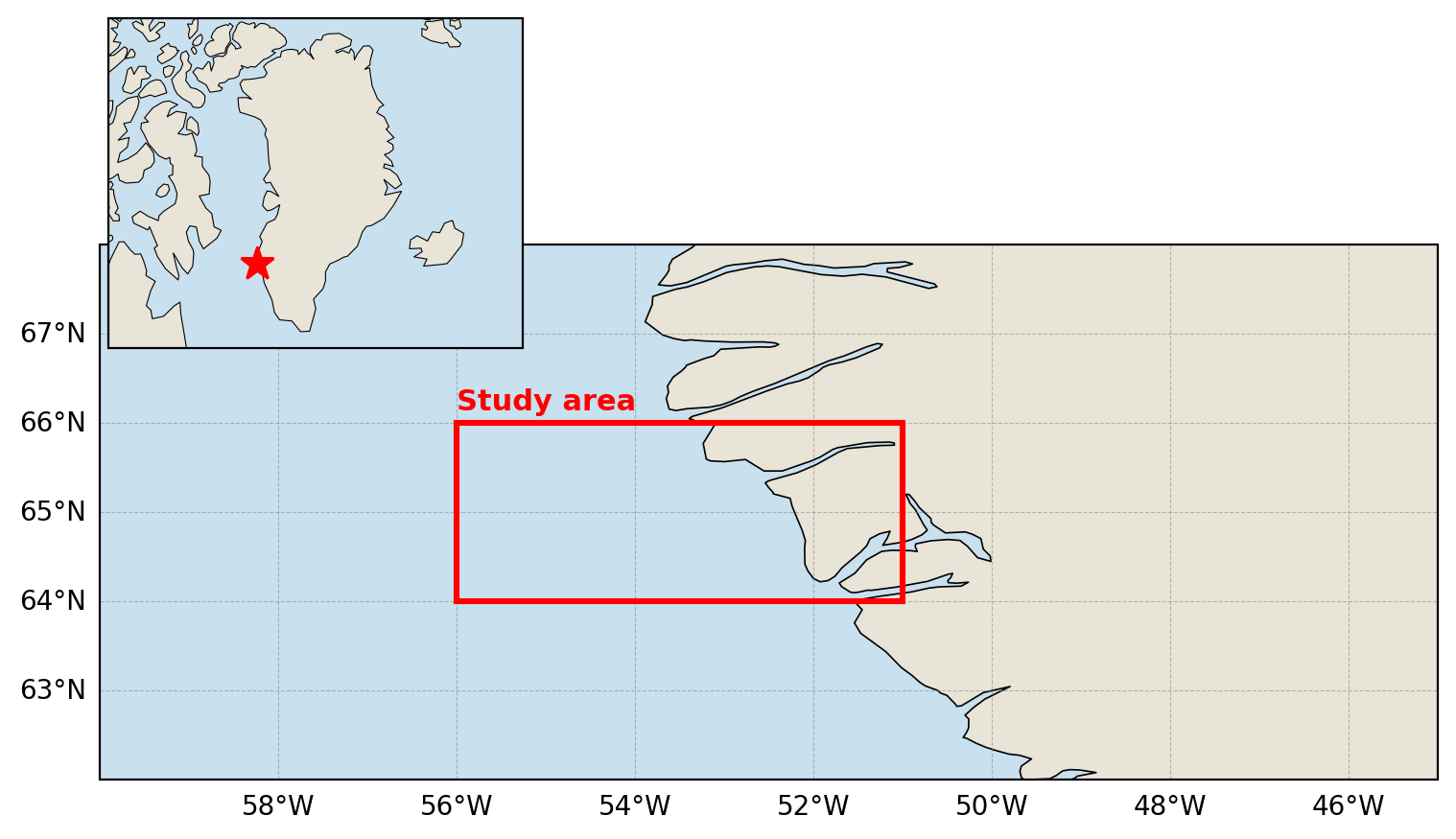}
  \caption{Study area on the West Coast of Greenland (64--66$^\circ$N, 56--51$^\circ$W). The bounding box spans the transition from open ocean through coastal rock and mixed-ice boundaries into the ice sheet.}
  \label{fig:studyarea}
\end{figure}

The area of interest is a bounding box on the west coast of Greenland (64.0$^\circ$N to 66.0$^\circ$N, 56.0$^\circ$W to 51.0$^\circ$W). It was selected because it spans the full transition from open ocean, across coastal bare rock, through debris-covered and mixed ice margins, into the ice-sheet interior, so that one area of interest contains every surface type the fusion is required to separate (Fig.~\ref{fig:studyarea}).

Arctic satellite imagery is frequently affected by cloud cover and topographic shadow. Therefore, observations within each seasonal window are combined into a single composite rather than analyzed individually. The acquisition pipeline, implemented using the Google Earth Engine
(GEE) Python API,\footnote{\url{https://earthengine.google.com/};
Python API: \url{https://developers.google.com/earth-engine/guides/python_install}}
aggregates observations over two seasonal windows: a three-month
summer period (June 1 to September 1) and a two-month winter period
(February 15 to April 15). Within each window, a median reducer is
applied independently to each optical band to generate a single
temporal composite. Median compositing reduces the influence of
transient cloud and shadow contamination by selecting the
per-pixel, per-band median across available observations. This
approach is particularly effective when a sufficient number of
clear observations are available, although it does not guarantee
the complete removal of residual cloud or shadow effects.
Median compositing has also been employed in large-scale automated
glacier mapping~\cite{zhang2021assessment, yan2021glacier,
lappe2026updating}. Before compositing, pixels flagged as cloud,
cloud shadow, or cirrus were excluded using bitwise masking of
the Landsat Collection 2 QA\_PIXEL band.

Alongside DL4GAM, we use the MEaSUREs Greenland Ice Mapping Project (GIMP) Land Ice and Ocean Classification Mask (NSIDC-0714)~\cite{howat2014greenland} as the second reference source for Greenland. GIMP provides a continuous land-ice reference over Greenland, whereas the West Greenland collection is constructed from seasonal Landsat~8 composites and subsequently divided into overlapping image patches. Table~\ref{tab:gimpcompare} summarizes the temporal and spatial alignment and the known discrepancies between the two products.

\begin{table*}[!t]
\centering
\caption{Comparison of the GIMP NSIDC-0714 2020 Land-Ice Mask and the GG-PILD Landsat~8 Imagery}
\label{tab:gimpcompare}
\footnotesize
\renewcommand{\arraystretch}{1.15}
\setlength{\tabcolsep}{4pt}

\begin{tabular}{
|>{\raggedright\arraybackslash}p{0.18\textwidth}
|>{\raggedright\arraybackslash}p{0.38\textwidth}
|>{\raggedright\arraybackslash}p{0.38\textwidth}|}
\hline

\textbf{Feature} &
\textbf{GIMP NSIDC-0714 (2020, 30 m)} &
\textbf{GG-PILD Imagery (2020)} \\
\hline

Temporal alignment &
Source-imagery window: 1 Jul--1 Oct 2020. &
Summer composite: 1 Jun--1 Sep 2020; winter composite: 15 Feb--15 Apr 2020. \\
\hline

Geographic overlap &
Greenland-wide coverage, approximately 58--82$^\circ$N, 90$^\circ$W--7$^\circ$E. &
West Greenland study area: 64--66$^\circ$N, 56--51$^\circ$W. \\
\hline

Spatial alignment &
Available at 30 m in EPSG:3413. &
Exported at 30 m in EPSG:3413 for the validation pipeline. \\
\hline

Sensor / source imagery &
The 2020 epoch is based on Landsat~8 OLI imagery; other GIMP epochs also incorporate Landsat~7 ETM+ and RADARSAT-1 SAR data. &
Landsat~8 Collection 2 Level-2 surface reflectance using Red, Green, Blue, NIR, SWIR1, and SWIR2 bands. \\
\hline

Season &
Primarily represents summer/ablation-season conditions. &
Contains separate summer and winter composites. \\
\hline

Glacier definition &
Maps land ice; perennial snowfields without identifiable glacier characteristics are not classified as land ice. &
The intended target is persistent land ice, including exposed glacier ice and snow-covered glacier surfaces; seasonal snow outside glacier boundaries is excluded. \\
\hline

Cloud contamination &
Distributed as a final land-ice classification mask rather than raw imagery; unsuitable cloud-contaminated imagery is avoided during mask construction. &
QA\_PIXEL masking removes cloud, cloud shadow, and cirrus before median temporal compositing. \\
\hline

Patch alignment / composite creation &
Continuous tiled 30 m GeoTIFF reference mask; GIMP does not provide $256\times256$ machine-learning patches. &
Seasonal Landsat composites are divided into overlapping $256\times256$ patches with a 64-pixel stride. \\
\hline

Debris-covered ice &
Debris-covered glacier margins are considered during manual delineation using visual and morphological information. &
Debris-covered ice is spectrally challenging for index-based labeling because debris can resemble surrounding rock. \\
\hline

Shadow-covered ice &
Provides a binary land-ice classification and does not contain a separate shadow class. &
Topographic shadow alters measured reflectance and can cause index-based labeling to confuse shadowed glacier ice with non-glacier terrain. \\
\hline

\end{tabular}
\end{table*}

The full-extent composites were divided into patches on a uniform dense grid. A sliding window was applied across the GeoTIFFs with a stride of 64 pixels to generate overlapping $256 \times 256$ pixel patches. Each resulting NetCDF (.nc) file includes 2D latitude and longitude arrays corresponding to the pixels in the patch, thereby preserving pixel-level geospatial referencing.

Two quality-control filters were applied during patch generation.
Patches containing more than 10\% no-data pixels were discarded,
as were boundary patches with non-finite geographic coordinates.
After filtering, the resulting dataset comprises 40{,}836 NetCDF
files.

The reference dataset, DL4GAM~\cite{diaconu2024dl4gam}, is built from Sentinel-2 imagery of the European Alps, covering 2015 with additional data from 2016 and 2017. It provides optical bands and binary glacier masks derived from an expert-built inventory. Of 4,395 glaciers, filtering to those larger than 0.1\,km\textsuperscript{2} and manual quality control leaves 1,593, still covering 93.3\% of the area, or 1{,}684.7\,km\textsuperscript{2}. The 2,251 patches are $256\times256$ pixels, or 2.56\,km on a side. One patch is taken at each glacier's centroid and further patches on a grid of centers spaced 128 pixels apart that fall on the glacier. It is used because its masks are expert-delineated, which gives the index comparison a reference independent of this work.

The four seasonal composites (summer and winter for 2015 and 2020) make up the Landsat~8 collection that ASFS labels to produce GG-PILD, and on which the supervised consistency checks of Section~\ref{subsec:experiments} are run.

\subsection{EAL: Empirical ANDSI--AGEI Labeling on DL4GAM}
\label{subsec:fusion}
The Landsat data used in this study are atmospherically corrected and are therefore appropriate for conducting pixel-level analysis, allowing us to focus on the performance of three indices: NDSI~\cite{hall1995development}, ANDSI~\cite{mohammadi2023superiority}, and AGEI~\cite{zhang2019automated}. These three indices were selected to represent complementary
spectral characteristics relevant to glacier detection. NDSI is
a widely established index for snow and ice mapping and serves
as a baseline for comparison. ANDSI was developed to improve
the discrimination of snow and glacier ice under challenging
conditions, including topographic shadow. AGEI was designed
specifically for glacier extraction and incorporates spectral
information intended to improve discrimination in the presence
of confounding surfaces, including water and exposed terrain.
Together, these indices capture complementary information
related to snow and ice, shadow, and water, motivating their
evaluation in a unified fusion framework rather than relying
on any individual index. The six surface-reflectance bands
used to calculate these indices, together with the QA\_PIXEL
quality band used for cloud and shadow masking, are summarized
in Table~\ref{tab:bands} of Appendix~\ref{app:implementation}.

All three indices are computed per pixel from the Landsat~8
surface-reflectance bands. NDSI~\cite{hall1995development}
contrasts green and shortwave-infrared (SWIR1) reflectance:

\begin{equation}
\text{NDSI} =
\frac{\text{SR\_B3} - \text{SR\_B6}}
{\text{SR\_B3} + \text{SR\_B6}}.
\end{equation}

ANDSI~\cite{mohammadi2023superiority} combines NDSI with the
Char Soil Index (CSI), defined as the ratio of near-infrared
(NIR) to SWIR2 reflectance. The combination incorporates
additional spectral information to improve the discrimination
of glacier surfaces from spectrally confounding features,
particularly shadowed terrain. Following the formulation of
Mohammadi et al., ANDSI is calculated as:

\begin{equation}
\text{CSI} =
\frac{\text{SR\_B5}}{\text{SR\_B7}},
\end{equation}

\begin{equation}
\text{ANDSI} =
\frac{\text{CSI}\cdot\text{NDSI} - 1}
{\text{CSI}\cdot\text{NDSI} + 1}.
\end{equation}

AGEI~\cite{zhang2019automated} combines red, NIR, and SWIR1
reflectance through a weighted band ratio:

\begin{equation}
\text{AGEI} =
\frac{a\cdot\text{SR\_B4} +
(1-a)\cdot\text{SR\_B5}}
{\text{SR\_B6}},
\quad a = 0.5.
\end{equation}

Each index is converted into a binary glacier mask by applying
an index-specific threshold calibrated against the reference
data. The corresponding threshold values are reported in
Section~\ref{subsec:experiments}. We first examine a hard
logical intersection as one strategy for combining the
individual index masks. Under this configuration, a pixel is
classified as glacier only if it exceeds the threshold of
every index included in the combination. This restrictive
criterion retains pixels supported by all selected indices
and can reduce false-positive detections associated with
individual indices. However, it may also exclude glacier
pixels that are not consistently detected across all indices,
resulting in a trade-off between precision and recall.
The magnitude of this trade-off depends on the spectral
characteristics of the surface and the selected indices.
We use the intersection configuration to examine the
complementarity of the indices and compare their individual
and combined behavior in Section~\ref{subsec:experiments}.

The EAL pseudo-labels, used for the earlier consistency check of Appendix~\ref{app:ealbaseline}, are generated by a weighted fusion that generalizes this hard intersection while preserving partial agreement between the indices. Using the best-performing pairing, ANDSI\,+\,AGEI (Section~\ref{subsec:experiments}), each index is first min--max normalized to $[0,1]$ over a calibrated interval that brackets its transition between glacier-covered and background surfaces,
\begin{equation}
\widehat{\text{ANDSI}} = \min\!\left(\max\!\left(\frac{\text{ANDSI}-0.2}{0.8-0.2},\,0\right),\,1\right),
\end{equation}
\begin{equation}
\widehat{\text{AGEI}} = \min\!\left(\max\!\left(\frac{\text{AGEI}-1.6}{2.2-1.6},\,0\right),\,1\right),
\end{equation}
where $\widehat{\text{ANDSI}}$ and $\widehat{\text{AGEI}}$ denote the normalized responses. The calibration intervals were set by inspection to bracket each index's glacier/background transition region rather than its full observed range. The two normalized indices are then combined as a weighted sum,
\begin{equation}
\label{eq:initialscore}
S = w_{A}\,\widehat{\text{ANDSI}} + w_{G}\,\widehat{\text{AGEI}}, \qquad w_{A}=0.4,\; w_{G}=0.6,
\end{equation}
where $w_{A}$ and $w_{G}$ are fusion weights (not thresholds) controlling each index's contribution to the combined score. They were set by evaluating several ANDSI/AGEI weightings and selecting the combination that performed best on the validation patches; the larger weight on AGEI reflects its role as the dominant discriminator established in Section~\ref{subsec:experiments}. The continuous score $S \in [0,1]$ is retained as a soft pseudo-label, and a binary pseudo-label is recovered by thresholding at $0.5$,
\begin{equation}
\label{eq:initialmask}
M =
\begin{cases}
1, & S \geq 0.5,\\
0, & \text{otherwise.}
\end{cases}
\end{equation}
Setting $w_{A}=w_{G}$ and replacing the weighted sum with a logical AND recovers the hard intersection as a special case; the weighted formulation instead preserves the graded agreement between the two indices that a strict intersection discards, which is beneficial when the score is used as a training target.

A total of seven spectral-index configurations were evaluated: standalone NDSI, ANDSI, and AGEI; the three pairwise combinations; and the full triple-index combination. The configurations are complementary by design: AGEI provides robustness against water false positives, ANDSI provides sensitivity in shadow regions, and NDSI provides an established snow-detection baseline.

EAL serves as the baseline configuration in this study. Its
spectral-index weights and thresholds are selected through
empirical inspection and calibrated using glacier-centered
alpine patches. As demonstrated in
Section~\ref{subsec:pooledfusion}, this configuration does not
transfer effectively to the Greenland domain. Nevertheless,
EAL provides a useful baseline for examining the behavior
of individual spectral indices and their combinations. This
comparison motivates ASFS, which replaces the manually
specified configuration with an automated procedure for
evaluating candidate index combinations and determining
their contributions to glacier segmentation.

\subsection{ASFS: Autonomous Spectral-Index Fusion Selection}
\label{subsec:pooledfusion}

Applied to the full Greenland collection, EAL, which was calibrated in Section~\ref{subsec:fusion}, over-detects severely. On held-out Greenland blocks it labels 10.2--11.0\% of pixels as glacier where the GIMP reference contains 1.1--3.3\%, giving a precision of 0.059--0.217 at a recall of 0.538--0.731, and it marks 10.1\% of open-water pixels as glacier (Section~\ref{subsec:fusioncompare}). The cause is a mismatch of domains rather than of indices. DL4GAM patches are centered on glaciers and contain roughly 36\% ice pixels, with no ocean, no sea ice and little seasonal snow, whereas the Greenland area of interest is dominated by ocean and coastal tundra and is 1--3\% ice over the same blocks. Weights and thresholds calibrated where snow and glacier ice are nearly coextensive do not transfer to scenes where they are not, and the normalization intervals and fusion weights of Section~\ref{subsec:fusion} were fixed by inspection on those alpine patches rather than estimated from data.

ASFS estimates a shared set of fusion parameters using the
pooled supervision from both reference datasets and selects
the spectral-index configuration automatically, rather than
relying on manual inspection. For a candidate configuration
containing $k$ indices, let $x_1,\ldots,x_k$ denote their
values and let $z_i=(x_i-\mu_i)/\sigma_i$ denote the
standardized value of index $i$, where $\mu_i$ and $\sigma_i$
are estimated from the pooled training data after source balancing and are shared by both sources. The fused score is
defined as
\begin{equation}
S = b + \sum_{i=1}^{k} w_i z_i,
\label{eq:pooledscore}
\end{equation}
where $b$ is the intercept and $w_i$ is the coefficient
associated with index $i$. The coefficients are estimated
by least squares against the pooled binary reference labels. 
The resulting continuous score is converted into a binary
glacier mask using a threshold $\tau$, selected to maximize
F1 on the held-out validation data:
\begin{equation}
M = \mathbf{1}[S \geq \tau].
\end{equation}
For each candidate index configuration, the fusion coefficients
are estimated using the pooled training data, while the decision
threshold is calibrated independently for each source using its
validation split. Each configuration is then evaluated on both
validation sources using their respective calibrated thresholds.
To favor configurations that perform consistently across the
two domains, configurations are ranked according to the minimum
of their two validation F1 scores. This criterion favors configurations that achieve satisfactory
performance on both sources rather than configurations whose
strong performance on one source compensates for weaker
performance on the other. When multiple configurations achieve
the same minimum F1 score, the configuration containing fewer
spectral indices is preferred, favoring a simpler fusion.
The selected configuration is subsequently evaluated on the
held-out test splits, which are not used during parameter
estimation, threshold calibration, or configuration selection.
\subsubsection{Pooled pixel table and supervision sources}
DL4GAM~\cite{diaconu2024dl4gam} provides expert glacier outlines
for the European Alps through its \texttt{mask\_all\_g\_id} layer,
while the Greenland Ice Mapping Project (GIMP) ice mosaic
(NSIDC-0714)~\cite{howat2014greenland} provides ice-sheet extent
on the same 30\,m EPSG:3413 grid as the Greenland composites.
Consequently, GIMP labels are transferred to the corresponding
image pixels through nearest-neighbor index lookup, without
resampling the reference raster. Summer composites are used
throughout the calibration process because the reference datasets
represent persistent glacier ice, whereas the spectral indices
can also respond to seasonal snow. Pixels are sampled subject
to a per-patch cap and combined into a pooled table containing
$6.6\times10^{7}$ rows.

Three properties of the pooled data require explicit handling.
First, glacier prevalence differs substantially between the
two sources: 35.8\% of DL4GAM pixels are labeled as glacier,
compared with 2.3\% in Greenland. To prevent the larger source
from dominating parameter estimation, the larger source is randomly subsampled to the pixel count of the smaller one before fitting; the glacier proportion within each source is left unchanged.

Second, data splits are performed at the group level rather
than randomly at the pixel level. For DL4GAM, glacier identity
is used as the grouping key, ensuring that pixels from the
same glacier do not occur across different splits. For
Greenland, patches are grouped into coarse
$1024\times1024$ spatial blocks. This prevents overlapping
patches, generated with a stride of 64 pixels, from being
distributed across different splits and introducing spatial
data leakage. Twenty percent of the groups are reserved for
testing, and 20\% of the remaining groups are used for
validation.

Third, the spectral indices are standardized before fitting
because their numerical ranges differ substantially. In
particular, AGEI and the Non-Binary Snow Index for
Multi-component Surfaces (NBSI-MS) are unbounded, whereas
the normalized-difference indices lie within $[-1,1]$.
Standardization places the indices on comparable scales
during coefficient estimation.

\subsubsection{Per-source decision thresholds}
Although the fusion coefficients are shared across the
two supervision sources, the decision threshold is calibrated
separately for each source. This distinction is important
because the optimal F1 threshold can vary with class
prevalence and differences in the score distributions between
domains. The fusion weights are estimated using the pooled
training data, while the threshold $\tau$ is selected
independently on each source's validation split to maximize
F1. The resulting source-specific thresholds are then applied
unchanged to their respective test splits. The test split is used only for the final evaluation; configuration ranking, coefficient fitting and threshold selection use only the training and validation splits. For generating
Greenland pseudo-labels, the Greenland-calibrated threshold
is used.

\subsubsection{Technical processing adjustments}
\label{subsubsec:adjustments}
Two processing operations are applied for robust parameter estimation and quality-controlled pseudo-label generation. Both are technical adjustments to the estimation procedure; neither is a physical reinterpretation of the reflectance values.

The first bounds the normalized-difference indices. Landsat Level-2 surface reflectance can return negative values over snow and water at low solar elevation, and where a band sum straddles zero an unmodified normalized difference is numerically unstable and can reach magnitudes of $10^{4}$. NDSI and NDWI are therefore formed from non-negatively clamped bands with a floored denominator,
\begin{equation}
\mathrm{NDSI}_c=\frac{g_c-s_c}{\max(g_c+s_c,\,\epsilon)},\quad
\mathrm{NDWI}_c=\frac{g_c-n_c}{\max(g_c+n_c,\,\epsilon)},
\label{eq:clamped}
\end{equation}
with $g_c=\max(\mathrm{SR\_B3},0)$, $s_c=\max(\mathrm{SR\_B6},0)$,
$n_c=\max(\mathrm{SR\_B5},0)$ and $\epsilon=0.01$, restoring the $[-1,1]$ range that a normalized difference must occupy. Values outside the clamped range are not treated as physically invalid; the operation prevents a small number of
extreme values from dominating a least-squares fit. It is applied identically during estimation and during mask generation, so the reported metrics and the distributed masks are computed from the same quantities. The clamp is applied to NDSI and NDWI only. The remaining indices retain their original definitions, so the configuration search is not strictly like-for-like: the selected pair receives a numerical stabilization that the alternatives do not. The effect is to make the comparison conservative in the opposite direction to the one that matters here, since the unclamped forms of NDSI and NDWI reach magnitudes of $10^{4}$ and would be rejected on numerical grounds rather than on discriminative performance. Clamping every normalized-difference index uniformly would remove the asymmetry and is left to future work.

The second concerns out-of-range reflectance, which affects under 1\% of summer pixels but 27--33\% of winter pixels. A filter admitting only pixels with all bands in $[0,1]$ removes 50--75\% of each set. An ablation over where this
filter is applied shows that applying it to every split \emph{lowers} Greenland precision, to 0.490 against 0.681 for the training-only rule, because ice observed at low solar elevation is itself frequently out of range: the filter
discards roughly 70\% of the GIMP ice pixels before it discards the open water it was intended to exclude. Evaluating on filtered splits would therefore measure performance on a subset from which most of the positive class has been deleted. The restriction is consequently applied to the training rows only, where removing extreme values stabilizes the least-squares estimate without
altering the class balance against which performance is judged. Validation, test and mask generation retain all computable pixels, so the calibrated threshold and the reported metrics correspond to the conditions under which the masks are produced. Because this filtering is confined to parameter estimation, it may introduce some variation between the training distribution and those of the validation and test splits; the metrics of Section~\ref{subsec:pooledresults} are reported on unfiltered splits for this reason.

\subsubsection{Configuration search}
Seven indices are considered: NDSI, ANDSI, AGEI, NDWI, the Normalized Difference Vegetation Index (NDVI), the Snow Water Index (SWI) and NBSI-MS. NDSI, ANDSI and AGEI are defined in Section~\ref{subsec:fusion}. The remaining four are \begin{equation} \text{NDVI} = \frac{\text{SR\_B5} - \text{SR\_B4}}{\text{SR\_B5} + \text{SR\_B4}}, \end{equation} \begin{equation} \text{NDWI} = \frac{\text{SR\_B3} - \text{SR\_B5}}{\text{SR\_B3} + \text{SR\_B5}}, \end{equation} \begin{equation} \text{SWI} = \frac{\text{SR\_B3}\,(\text{SR\_B5} - \text{SR\_B6})}                   {(\text{SR\_B3} + \text{SR\_B5})(\text{SR\_B5} + \text{SR\_B6})}, \end{equation} \begin{multline} \text{NBSI-MS} = k\,(\text{SR\_B3} + \text{SR\_B4} + \text{SR\_B5}) \\ - \left(\frac{\text{SR\_B2} + \text{SR\_B7}}{\text{SR\_B3}} + \text{SR\_B6}\right), \end{multline} with $k = 0.36$. NDVI follows Tucker~\cite{tucker1979red}. NDWI is the green/near-infrared formulation of McFeeters~\cite{mcfeeters1996}, which responds positively to open water, rather than the near-infrared/shortwave-infrared index of Gao~\cite{gao1996ndwi}; the distinction matters here because the fitted NDWI weight is negative and the rule is read as NDSI with a water-suppression term. SWI follows Dixit et al.~\cite{dixit2019swi} and NBSI-MS follows Arreola-Esquivel et al.~\cite{arreola2021nbsi}, whose empirical coefficient $k$ was selected over the range $0.34$--$0.38$. In NBSI-MS the shortwave-infrared term lies outside the ratio, as published. The clamping of Equation~\eqref{eq:clamped} applies to NDSI and NDWI only, and ANDSI is formed from the unclamped NDSI so that all configurations remain comparable with EAL. All combinations containing up to four indices are evaluated, yielding 98 configurations. Each configuration is fitted and thresholded using the procedure described above. Configurations are ranked by their worst-case per-source F1 score, defined as the minimum F1 across the two reference sources. This criterion favors configurations that maintain adequate performance on both domains, rather than allowing strong performance on one source to compensate for weak performance on the other. Each F1 is measured on the held-out test split of its source, at that source's own validation-calibrated threshold. Ties are broken in favor of the configuration with fewer indices, and the top-ranked configuration is selected.

\subsubsection{Delivered pseudo-label fields}

Each GG-PILD patch contains three pseudo-label fields:
the binary glacier mask \texttt{mask\_glacier}, the continuous
fusion score \texttt{mask\_score} defined in
Equation~\eqref{eq:pooledscore}, and the computability flag
\texttt{mask\_valid}. The fitted parameters are also stored
as file attributes to document the configuration used to
generate the pseudo-labels (Table~\ref{tab:maskvars}).

The \texttt{mask\_valid} field indicates data availability
rather than prediction quality. Reflectance values are
clamped and index denominators are floored before the indices
are calculated. Consequently, non-finite index values arise
from missing or invalid input reflectance values, rather
than from zero denominators. Since \texttt{mask\_glacier}
is set to zero for both non-glacier and no-data pixels,
\texttt{mask\_valid} distinguishes valid background
predictions from pixels for which no prediction can be
computed. This flag is therefore used to exclude no-data
pixels from the loss in all supervised experiments.

\begin{table*}[!t]
\caption{Variables and Attributes Written into Every Patch of GG-PILD}
\label{tab:maskvars}
\centering
\footnotesize
\renewcommand{\arraystretch}{1.15}
\begin{tabularx}{\textwidth}{|>{\raggedright\arraybackslash}p{3.0cm}|
                              >{\raggedright\arraybackslash}p{1.9cm}|
                              >{\raggedright\arraybackslash}X|
                              >{\raggedright\arraybackslash}p{3.1cm}|}
\hline
\textbf{Name} & \textbf{Type} & \textbf{Meaning} & \textbf{Value} \\
\hline
\multicolumn{4}{|l|}{\textit{Variables}} \\
\hline
\texttt{band\_data} & float32, $6\times256\times256$ &
Landsat~8 C2 L2 surface reflectance, six bands, copied unchanged from the source
patch (red, green, blue, NIR, SWIR1, SWIR2) & --- \\
\hline
\texttt{lat}, \texttt{lon} & float32, $256\times256$ &
Per-pixel latitude and longitude (EPSG:4326), copied unchanged & --- \\
\hline
\texttt{mask\_glacier} & int8, $256\times256$ &
Binary glacier pseudo-label: 1 where $S\geq\tau$ and the pixel is valid,
0 otherwise & \texttt{0} = background, \texttt{1} = glacier \\
\hline
\texttt{mask\_score} & float32, $256\times256$ &
Continuous fused score $S$ of Equation~\eqref{eq:pooledscore}, retained as a soft
pseudo-label; NaN where the pixel is invalid & --- \\
\hline
\texttt{mask\_valid} & int8, $256\times256$ &
1 where NDSI and NDWI are both computable. Bands are clamped to be non-negative
and both denominators floored, so an index can be non-finite only where a
reflectance band is itself absent; this is a data-coverage flag, not a quality
flag & \texttt{0} = invalid, \texttt{1} = valid \\
\hline
\multicolumn{4}{|l|}{\textit{Attributes of} \texttt{mask\_glacier}
\textit{, recording the fitted configuration}} \\
\hline
\texttt{config} & str &
Index configuration selected by the ASFS fit & \texttt{ndsi+ndwi} \\
\hline
\texttt{threshold} & float64 &
Greenland-calibrated decision threshold $\tau$ on $S$; the DL4GAM threshold of
0.514264 is not used here & \texttt{0.824667} \\
\hline
\texttt{intercept\_z} & float64 &
Intercept $b$ of the linear fit on standardized indices & \texttt{0.268783} \\
\hline
\texttt{weight\_ndsi} & float64 &
Weight on standardized NDSI & \texttt{0.422993} \\
\hline
\texttt{weight\_ndwi} & float64 &
Weight on standardized NDWI; negative, acting as water suppression &
\texttt{-0.153760} \\
\hline
\texttt{mean\_ndsi}, \texttt{std\_ndsi} & float64 &
Training-set mean and standard deviation used to standardize NDSI &
\texttt{0.140497}, \texttt{0.508135} \\
\hline
\texttt{mean\_ndwi}, \texttt{std\_ndwi} & float64 &
Training-set mean and standard deviation used to standardize NDWI &
\texttt{-0.002259}, \texttt{0.266864} \\
\hline
\texttt{source} & str &
Provenance tag for the fit & \texttt{pooled\_dl4gam\_gimp} \\
\hline
\texttt{source\_detail} & str &
How the weights were fitted & Pooled DL4GAM\,+\,GIMP, source-balanced, summer,
training-only reflectance filter \\
\hline
\texttt{note} & str &
Labeling-time caveat & Greenland-calibrated threshold; no reflectance filter
applied at labelling \\
\hline
\end{tabularx}
\end{table*}

\subsection{Experiments}
\label{subsec:experiments}

 Training schedules and hyperparameter searches are given in Appendix~\ref{app:implementation}.

\subsubsection{Multi-fusion Indexing}
The goal of these experiments is to first evaluate the performance of the spectral-fusion method across different single-index and multi-index configurations, identify the best-performing combination, and subsequently apply it to generate glacier pseudo-labels. We proceeded in two stages: a preliminary stage on Greenland Landsat~8 scenes, where index outputs were compared against the multispectral Landsat~8 composites by visual inspection to select per-index thresholds and shortlist promising configurations, followed by a quantitative calibration and comparison stage (Section~\ref{sec:results}) on the independent, expert-annotated DL4GAM dataset.

Each of the three indices (NDSI, ANDSI, and AGEI) was thresholded independently before fusion. Candidate thresholds were chosen qualitatively. For each index we rendered its binary mask at several candidate cut values over Greenland composites covering open water, topographic shadow, clean snow and mixed terrain, and placed each mask beside the corresponding multispectral Landsat~8 composite to judge which surfaces were being gained and lost. On that basis we took an AGEI threshold of $2.0$, which removed most false detections over shadowed terrain and blue-green meltwater while keeping clean snow, and retained $1.8$ as a higher-recall alternative; an ANDSI threshold of $0.7$, as a compromise between suppressing water and keeping snow in shadow; and the conventional NDSI threshold of $0.4$ as a baseline. These values were then fixed and carried unchanged into the quantitative DL4GAM evaluation of Section~\ref{sec:results}. No threshold was tuned on DL4GAM, so the per-index operating points are independent of the data used to rank the configurations.

\subsubsection{Pseudo-Label Consistency Check: U-Net and SegFormer}
\label{subsec:unet}

\begin{figure*}[!t]
\centering
\includegraphics[width=\textwidth]{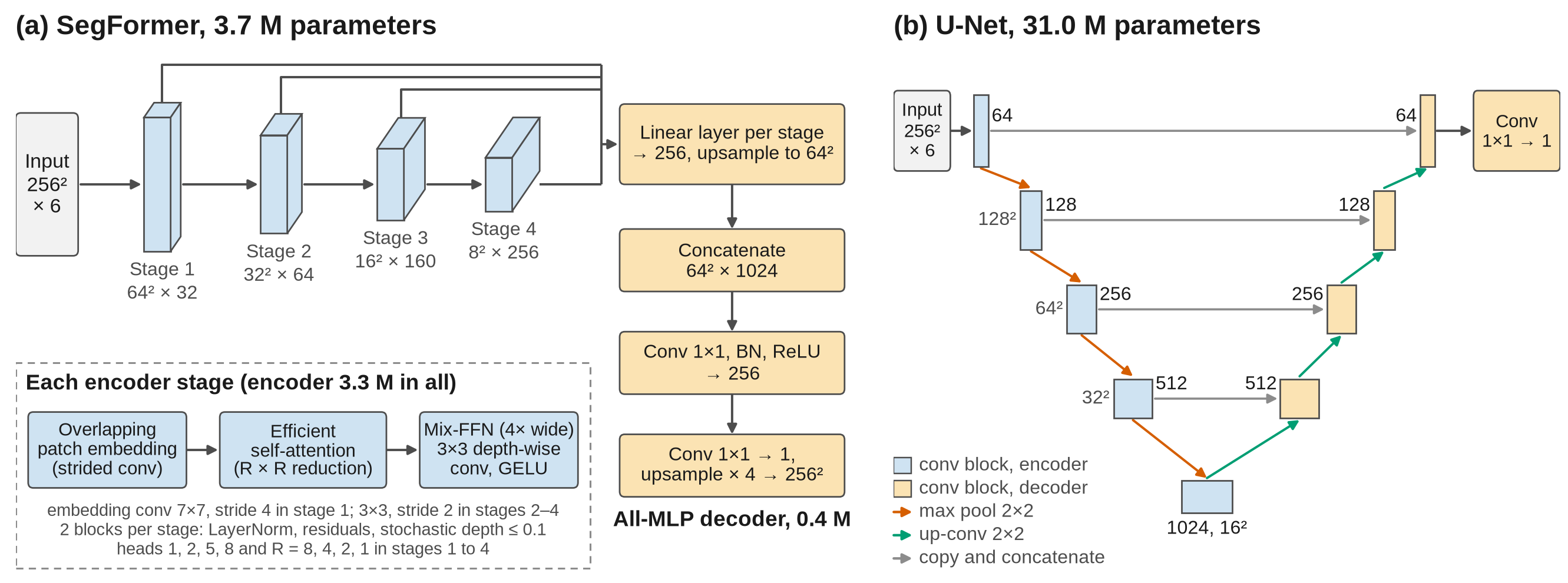}
\caption{Architectures of the two segmentation models trained on GG-PILD. (a) SegFormer: a four-stage hierarchical transformer encoder (overlapping patch embeddings, efficient self-attention with spatial reduction $R$, Mix-FFN) and an all-MLP decoder that fuses the four stages at $64\times64$ before a $4\times$ upsampling to the input size; 3.7\,M parameters. (b) U-Net: a four-level encoder--decoder with skip connections, base width 64 and a 1024-channel bottleneck; 31.0\,M parameters. Both take the six Landsat~8 surface-reflectance bands as a $256\times256\times6$ input and output one logit map.}
\label{fig:architectures}
\end{figure*}

To verify the quality and internal consistency of the pseudo-labels, we trained segmentation models to recover them directly from the multispectral patches. Two architectures are used (Fig.~\ref{fig:architectures}): a U-Net~\cite{ronneberger2015u}, a convolutional four-level encoder--decoder with skip connections (31.0\,M parameters), and a SegFormer~\cite{xie2021segformer}, a hierarchical transformer encoder with an all-MLP decoder (3.7\,M parameters). Both are detailed in Appendix~\ref{app:architectures}.

Both networks ingest six-channel input patches of size $256\times256$, corresponding to the surface-reflectance bands (Red, Green, Blue, NIR, SWIR1, SWIR2), and predict a single-channel logit map that is thresholded at $0.5$ to yield a binary glacier mask. The training targets are the binary ASFS pseudo-labels distributed with GG-PILD (Section~\ref{subsec:pooledfusion}); pixels flagged invalid in \texttt{mask\_valid} are excluded from the loss and from every metric. Because these targets are fusion-derived rather than manually annotated, agreement with held-out pseudo-labels measures how consistently the ASFS labeling can be learned, not absolute glacier-detection accuracy; accuracy against independent references is reported in Section~\ref{subsec:supervised}. An earlier U-Net trained on the EAL labels is kept for comparison in
Appendix~\ref{app:ealbaseline}.

Two variants were trained against the ASFS labels: one on the summer composites alone, and one on all four year--season composites, with splits made on 30\,km ground blocks so that no test area shares a pixel with training or validation. Winter agreement is reported for both variants, but it measures recovery of a labeling rule that Section~\ref{subsec:winterlimit} shows is unreliable in winter, and is not glacier-detection performance.

\section{Results and Analysis}
\label{sec:results}

For every configuration we report precision $=\mathrm{TP}/(\mathrm{TP}+\mathrm{FP})$, recall $=\mathrm{TP}/(\mathrm{TP}+\mathrm{FN})$, $\text{F1}=2\cdot(\text{precision}\cdot\text{recall})/(\text{precision}+\text{recall})$, and the Intersection over Union $\text{IoU}=\mathrm{TP}/(\mathrm{TP}+\mathrm{FP}+\mathrm{FN})$. Index configurations were first narrowed by visual inspection on Greenland scenes and then quantitatively evaluated on the DL4GAM alpine glacier dataset~\cite{diaconu2024dl4gam}, a Sentinel-2 collection with expert glacier annotations spanning snow, debris, shadow, and mixed terrain. All quantitative index metrics reported below are computed against these expert annotations.

In the preliminary visual comparison, the single indices behaved as expected from their construction: NDSI achieved the highest recall but the largest false-positive counts in water and mixed terrain, ANDSI achieved the highest precision but missed genuine glacier ice, and AGEI achieved high recall with poor precision in shadow and mixed regions. Among the combinations, NDSI\,+\,ANDSI reduced to ANDSI, the full triple combination reproduced ANDSI\,+\,AGEI, and NDSI\,+\,AGEI largely tracked NDSI, so the only configuration that meaningfully shifted the operating point was ANDSI\,+\,AGEI. Adding NDSI to ANDSI\,+\,AGEI produced identical results in every region, confirming that AGEI is the dominant filter and that the triple combination offers no benefit. ANDSI\,+\,AGEI was therefore selected as the EAL configuration, and was used to generate a first set of Greenland pseudo-labels; Section~\ref{subsec:fusioncompare} shows that this rule does not transfer to the Greenland domain, and the distributed labels come from ASFS (Section~\ref{subsec:pooledfusion}).

To check this preliminary choice against labels we did not draw ourselves, we evaluated all seven configurations on representative validation patches drawn from the DL4GAM dataset, one per terrain type (Figs.~\ref{fig:indexcompare_snow}--\ref{fig:indexcompare_shadow} in Appendix~\ref{app:additional}). The per-terrain F1 scores are reported in Table~\ref{tab:indexval} in Appendix~\ref{app:additional}. On clean snow every configuration performs near ceiling ($\text{F1}\approx0.97$), so the indices are separated only on the harder terrains. There, the ANDSI\,+\,AGEI fusion gives the best balance: it attains the highest F1 of any configuration on debris (0.40), shadow (0.30), and mixed terrain (0.43), narrowly ahead of the strongest single index in each case (ANDSI at 0.39 on debris, AGEI at 0.28 and 0.41 on shadow and mixed). The absolute scores on these terrains remain low, reflecting the intrinsic spectral ambiguity of debris, shadow, and mixed surfaces, but the fusion is consistently the most reliable option and never the worst on any terrain. Adding NDSI to ANDSI\,+\,AGEI reproduces the pairing's scores almost exactly, confirming that the third index contributes no additional information.

\begin{figure*}[!tbp]
  \centering
  \includegraphics[width=\textwidth]{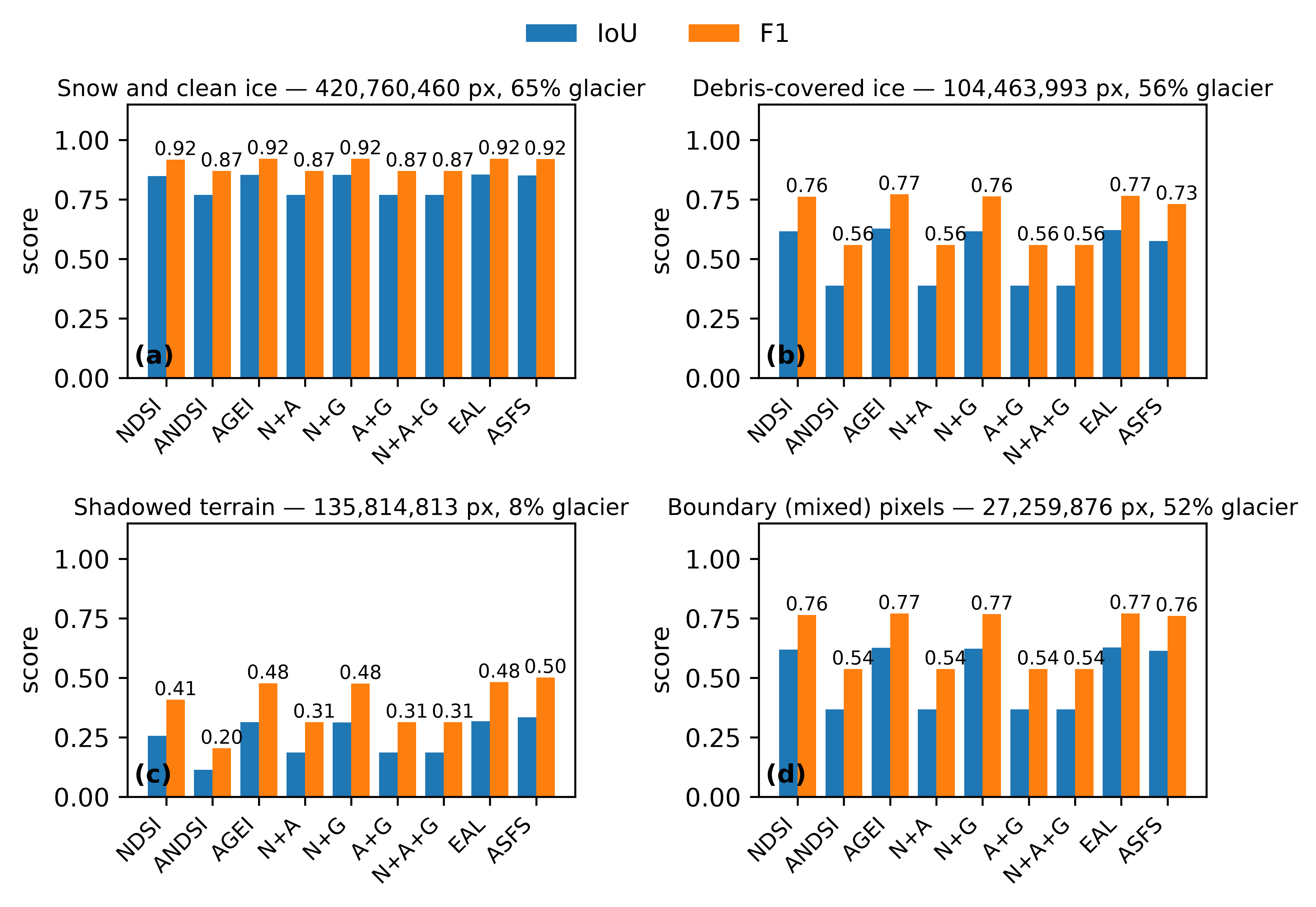}
  \caption{IoU and F1 against the DL4GAM expert annotations, by terrain (snow, debris, shadow and mixed), for the seven single- and multi-index configurations, the EAL fusion and the ASFS NDSI\,+\,NDWI fusion. Each terrain is
  scored on a dilated neighborhood rather than on its own pixels, so that both
  classes are present and precision is not unity by construction.}
  \label{fig:iou}
\end{figure*}

\begin{figure*}[!tbp]
  \centering
  \includegraphics[width=0.85\textwidth]{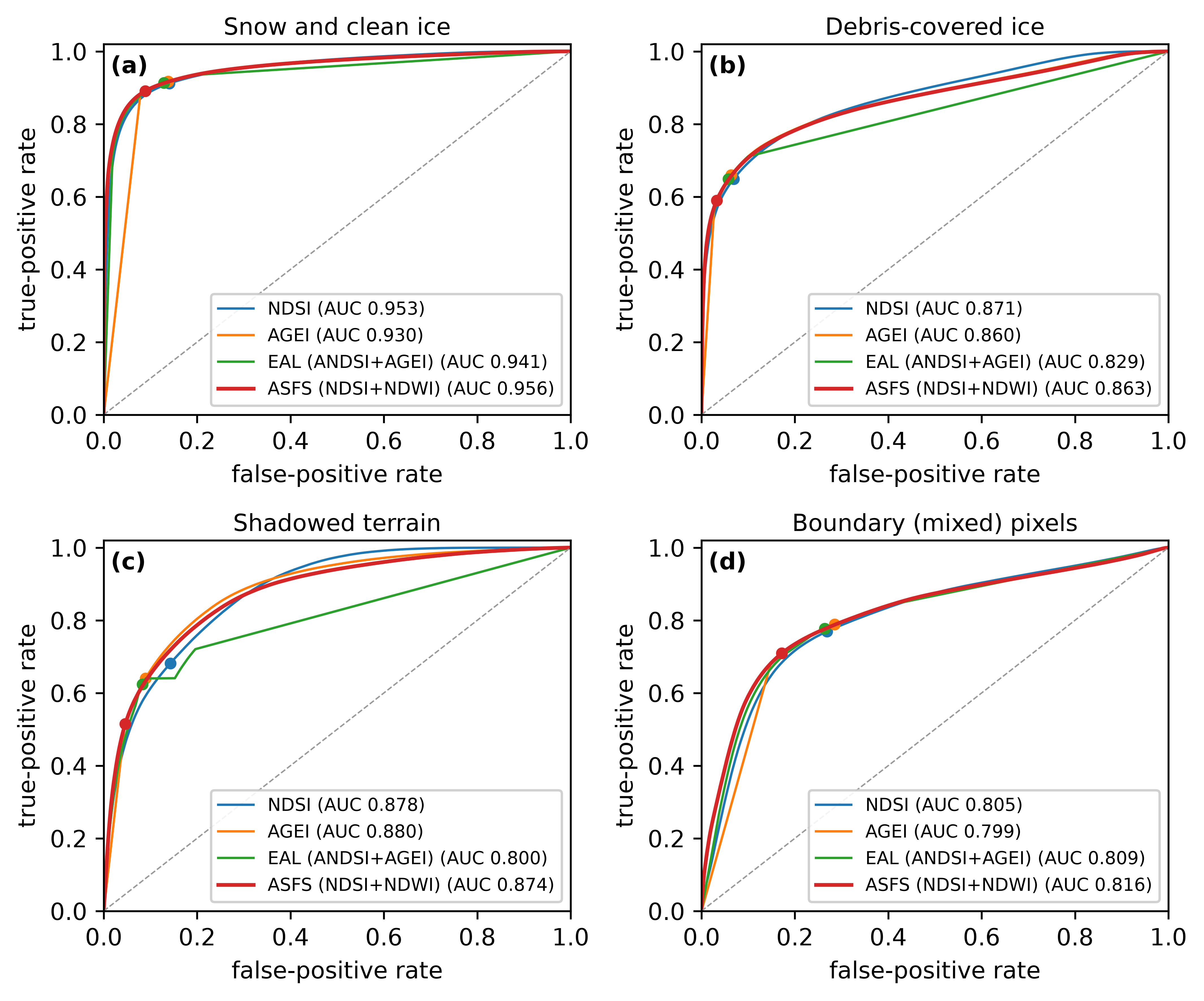}
  \caption{ROC curves with AUC for the continuous NDSI, AGEI, EAL and ASFS scores against the DL4GAM expert annotations, across the four terrain types; markers give each score's operating threshold. The diagonal is
  the no-skill reference.}
  \label{fig:roc}
\end{figure*}

The behavior of ASFS across terrain is resolved in Figs.~\ref{fig:iou} and~\ref{fig:roc}, which score it against the DL4GAM expert annotations on snow, debris, shadow and mixed surfaces. The four terrain zones are built from DL4GAM's own layers: snow is clean, unshadowed glacier ice and debris is debris-covered ice, each dilated by 100\,m so that both classes are present and precision is not unity by construction; shadow is every pixel whose mean visible reflectance is below 0.10; and mixed is the $\pm$20\,m band around the glacier outline.

\subsection{ASFS Results}
\label{subsec:pooledresults}

\begin{figure}[!t]
  \centering
  \includegraphics[width=\columnwidth]{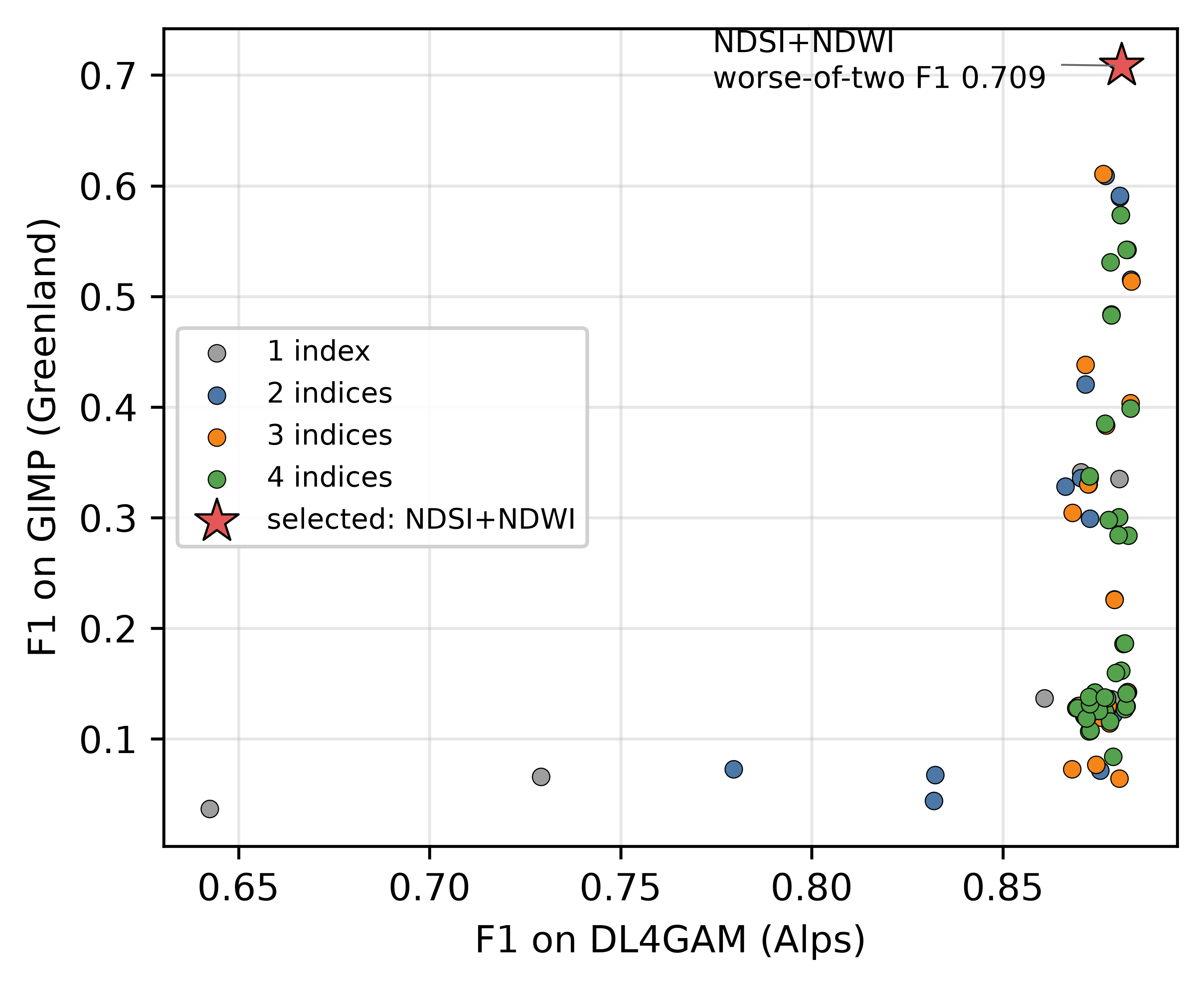}
  \caption{Test F1 of all 98 ASFS configurations on DL4GAM against GIMP, each with its own per-source threshold, colored by the number of indices. Configurations are ranked by the worse of the two scores; the selected NDSI\,+\,NDWI (star) is highest on that criterion, with NDSI\,+\,ANDSI\,+\,NDWI almost coincident beneath it.}
  \label{fig:combof1}
\end{figure}

\begin{figure*}[!t]
  \centering
  \includegraphics[width=\textwidth]{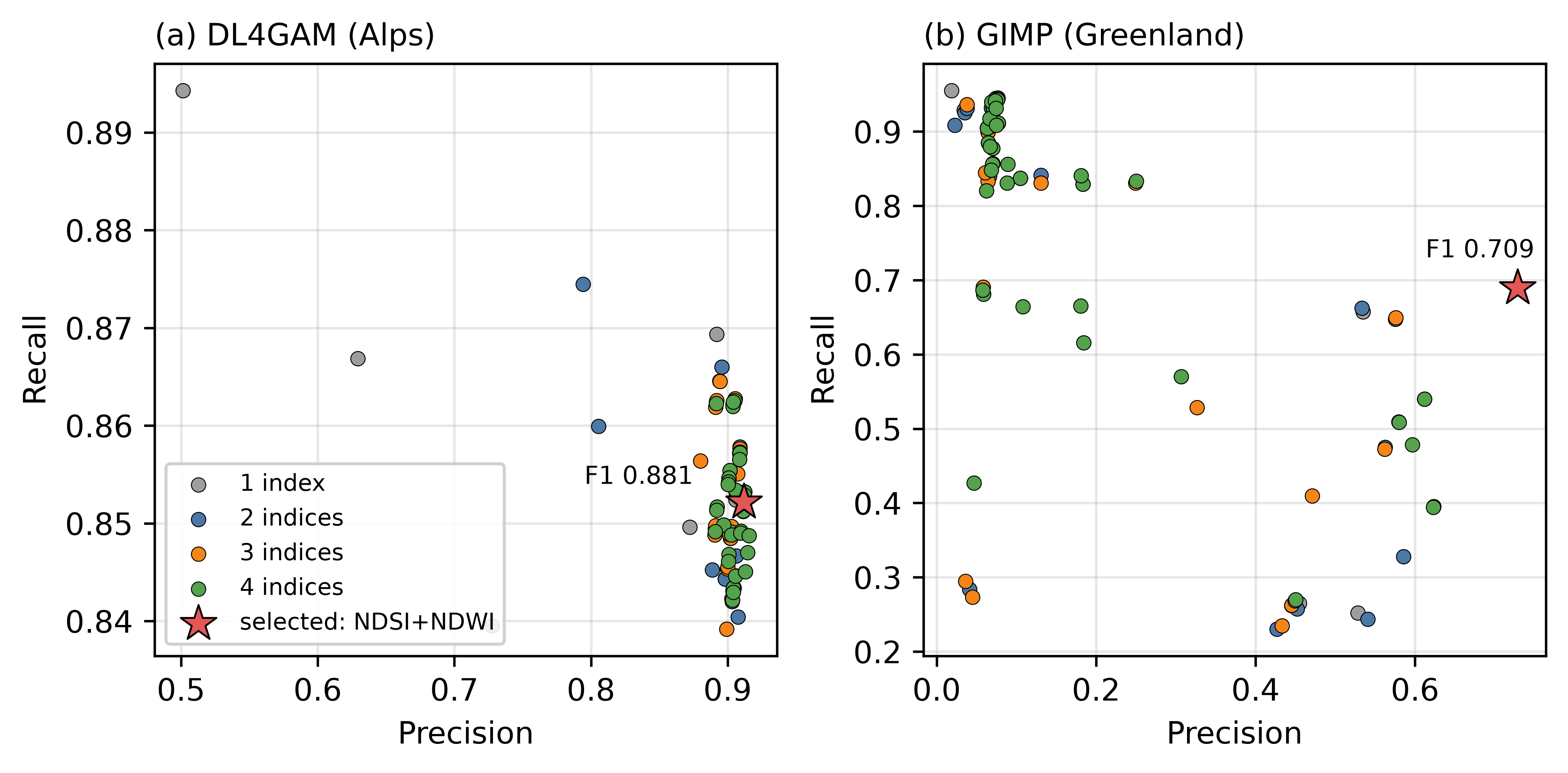}
  \caption{Test precision and recall of all 98 ASFS configurations against (a) the DL4GAM expert annotations and (b) the GIMP ice mask, each at its per-source threshold, colored by the number of indices. The star marks the selected NDSI\,+\,NDWI fusion.}
  \label{fig:combopr}
\end{figure*}

\begin{figure*}[!t]
\centering
\includegraphics[width=0.9\textwidth]{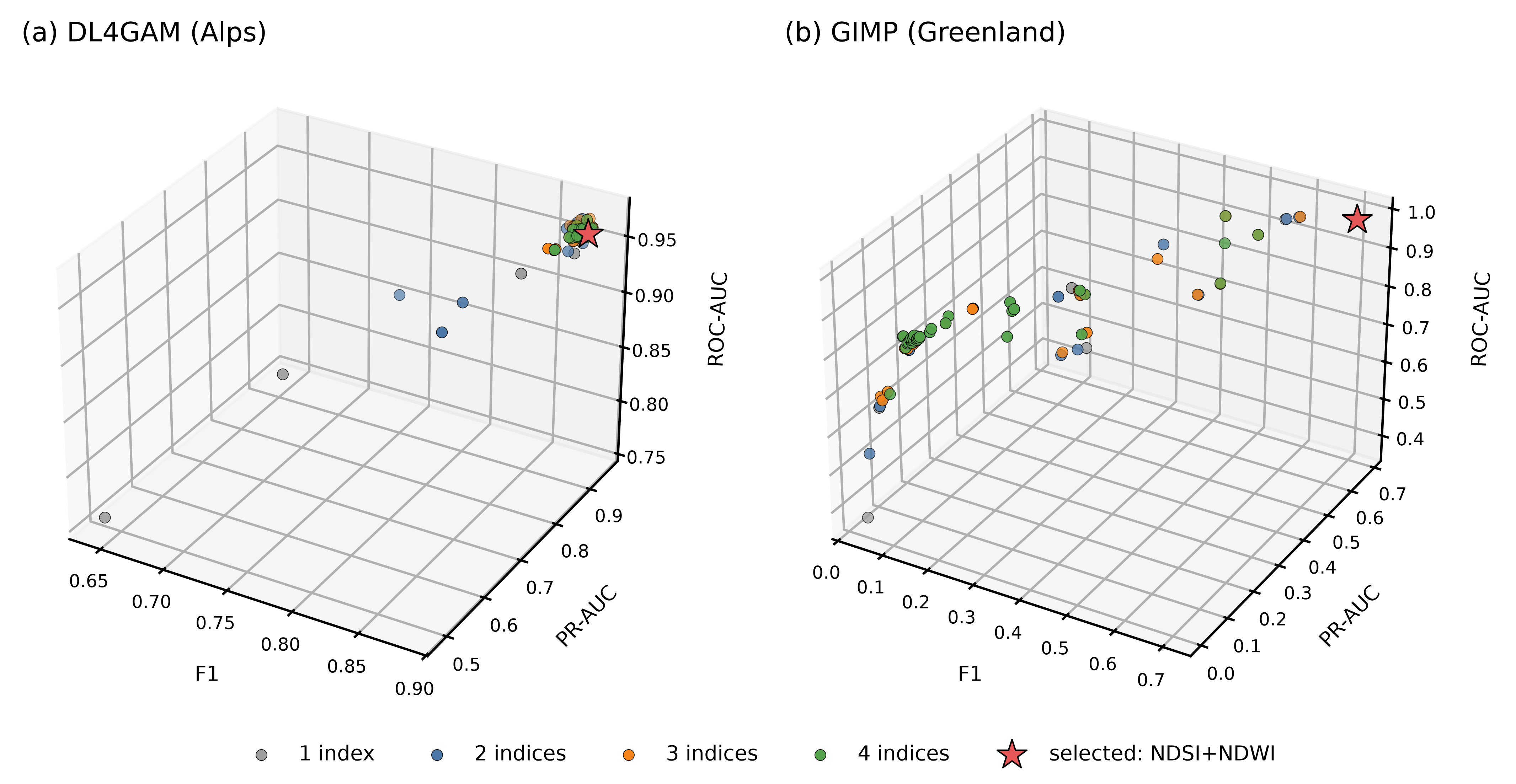}
\caption{F1, PR-AUC and ROC-AUC of all 98 ASFS configurations on the held-out test split of (a) DL4GAM and (b) GIMP. Color gives the number of indices; the star marks the selected NDSI\,+\,NDWI configuration. F1 is measured at each source's calibrated threshold, while the two AUCs do not depend on a threshold. On GIMP, NDSI\,+\,NDWI has the highest ROC-AUC (0.983) and the second-highest PR-AUC (0.680). On DL4GAM its PR-AUC (0.944) and ROC-AUC (0.957) lie inside the tight cluster formed by most configurations. ASFS selects on the worse of the two per-source F1 scores rather than on AUC.}
\label{fig:combo_3d}
\end{figure*}

Table~\ref{tab:pooledconfigs} lists the ten configurations, out of the 98 evaluated, with the highest worse per-source F1, the selection metric defined in Section~\ref{subsec:pooledfusion}; Figs.~\ref{fig:combof1} and~\ref{fig:combopr} show all 98. For all ten the worse score is the GIMP one. On DL4GAM they lie between 0.876 and 0.883, too close for that source to separate them, whereas on GIMP they range from 0.542 to 0.709, so the ranking is determined almost entirely by the Greenland results. NDSI\,+\,NDWI and NDSI\,+\,ANDSI\,+\,NDWI tie at the top with a GIMP F1 of 0.7085, and NDSI\,+\,NDWI is selected under the tie-break because it uses fewer indices. Its lead does not depend on the choice of threshold. On the two threshold-free measures of Fig.~\ref{fig:combo_3d}, ROC-AUC and PR-AUC, it has the highest GIMP ROC-AUC of the 98 configurations (0.983) and the second-highest GIMP PR-AUC (0.680), behind only the tied three-index configuration. By comparison, the median configuration reaches a GIMP ROC-AUC of 0.856, a PR-AUC of 0.046 and an F1 of 0.14.

\begin{figure}[!t]
\centering
\includegraphics[width=\columnwidth]{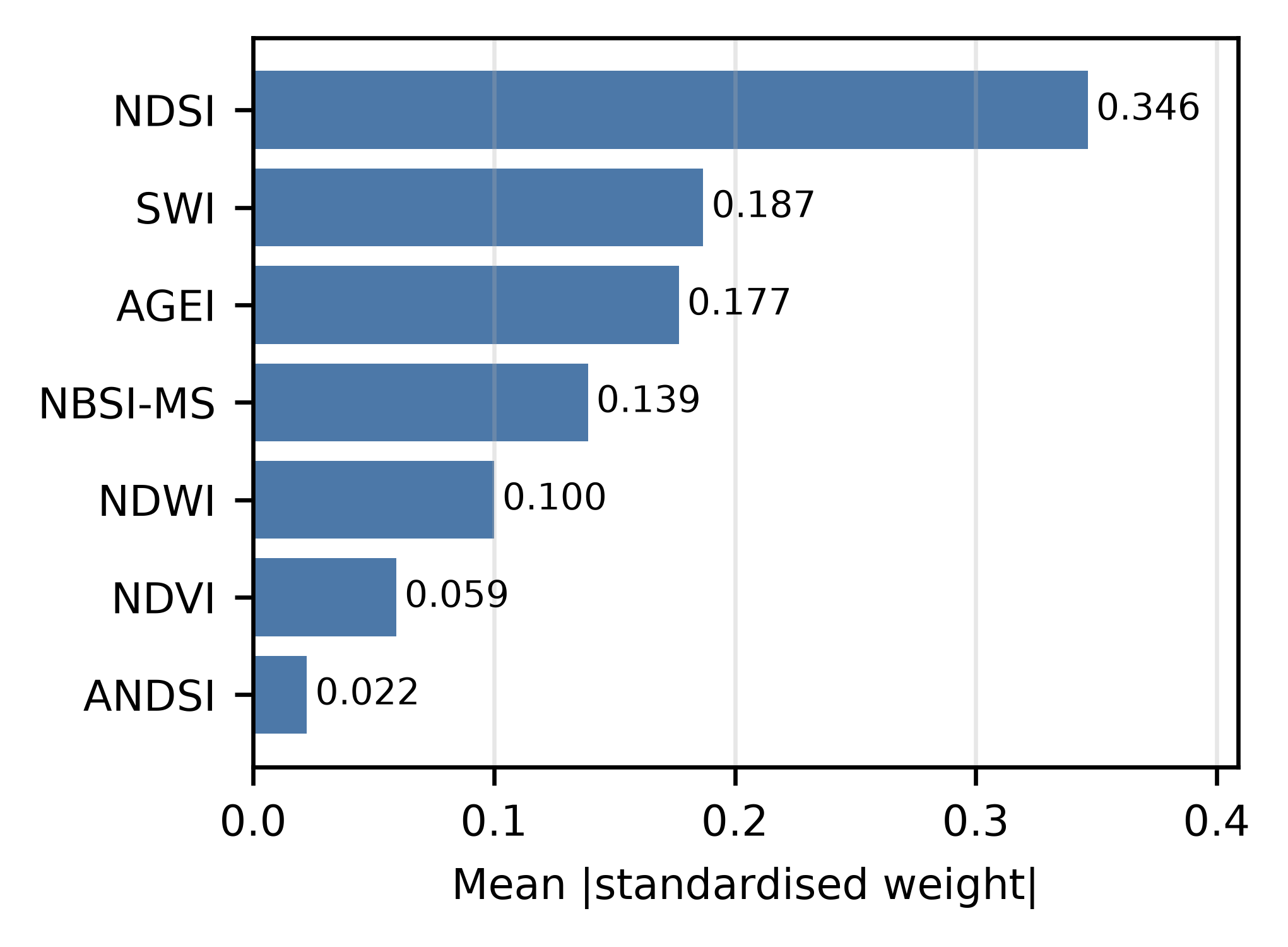}
\caption{Contribution of each spectral index to the ASFS fusion, measured as the mean absolute standardized weight of that index over every configuration that contains it (98 configurations, linear fit on z-scored indices). NDSI carries the most weight and ANDSI the least. The indices are correlated, so within a single configuration the weight is shared among them; the averages show overall tendencies, not independent effects.}
\label{fig:combo_importance}
\end{figure}

The fitted parameters of the selected fusion are given in Table~\ref{tab:pooledparams}. Both weights apply to standardized indices, so their magnitudes are directly comparable: NDSI receives $+0.423$ and NDWI $-0.154$, so a stronger water response lowers the fused score, consistent with the suppression of water-related detections. In the tied three-index configuration the fitted ANDSI weight is $-0.0015$, about one hundredth of the NDWI weight, and the NDSI and NDWI weights are unchanged to three decimal places, so ANDSI contributes almost nothing. The same ordering holds across the whole search. Fig.~\ref{fig:combo_importance} averages the absolute standardized weight of each index over every configuration that contains it: NDSI has the largest mean magnitude (0.346) and ANDSI the smallest (0.022). Table~\ref{tab:indextop10} breaks the ten configurations down by the four DL4GAM terrain zones, in the same order. On snow and mixed terrain they are nearly indistinguishable (F1 0.910--0.914 and 0.755--0.764). The six configurations that contain NBSI-MS (ranks 3--6, 9 and 10) are somewhat better on debris (0.749--0.770 against 0.729). The clearest difference is in shadow, where NDSI\,+\,NDWI reaches 0.502 while those six fall to 0.227--0.445. EAL, scored on the same pixels, is competitive on this alpine source, on which it was tuned; its failure is in Greenland (Section~\ref{subsec:fusioncompare}).

\begin{table}[!htbp]
\caption{The Ten Configurations with the Highest Worse Per-Source F1, the ASFS Selection Metric. F1 Is Measured on Each Source's Held-Out Test Split at Its Own Threshold; for All Ten the Worse Score Is the GIMP One. Ties Are Ordered by Number of Indices. The best value in each column is in bold, including ties; the selected configuration is marked with $^{\dagger}$}
\label{tab:pooledconfigs}
\centering
\renewcommand{\arraystretch}{1.2}
\footnotesize
\setlength{\tabcolsep}{3pt}
\begin{tabular}{|c|l|c|c|}
\hline
\textbf{\#} & \textbf{Configuration} & \textbf{F1 (DL4GAM)} & \textbf{F1 (GIMP)} \\
\hline
1  & NDSI+NDWI$^{\dagger}$     & 0.8810 & \textbf{0.7085} \\
\hline
2  & NDSI+ANDSI+NDWI           & 0.8810 & \textbf{0.7085} \\
\hline
3  & ANDSI+NDWI+NBSI-MS        & 0.8763 & 0.6105 \\
\hline
4  & NDWI+NBSI-MS              & 0.8768 & 0.6093 \\
\hline
5  & ANDSI+NBSI-MS             & 0.8806 & 0.5911 \\
\hline
6  & NBSI-MS                   & 0.8806 & 0.5897 \\
\hline
7  & NDSI+AGEI+NDWI            & 0.8808 & 0.5735 \\
\hline
8  & NDSI+ANDSI+AGEI+NDWI      & 0.8808 & 0.5735 \\
\hline
9  & AGEI+NDWI+NBSI-MS         & \textbf{0.8826} & 0.5420 \\
\hline
10 & ANDSI+AGEI+NDWI+NBSI-MS   & 0.8823 & 0.5420 \\
\hline
\end{tabular}
\end{table}

\begin{table}[!htbp]
\caption{Fitted Parameters of the Selected NDSI\,+\,NDWI Fusion}
\label{tab:pooledparams}
\centering
\renewcommand{\arraystretch}{1.2}
\footnotesize
\begin{tabular}{|l|c|}
\hline
\textbf{Parameter} & \textbf{Value} \\
\hline
Intercept $b$ & $+0.268783$ \\
\hline
Weight $w_{\mathrm{NDSI}}$ (standardized) & $+0.422993$ \\
\hline
Weight $w_{\mathrm{NDWI}}$ (standardized) & $-0.153760$ \\
\hline
NDSI mean / standard deviation & $0.140497$ / $0.508135$ \\
\hline
NDWI mean / standard deviation & $-0.002259$ / $0.266864$ \\
\hline
Threshold $\tau$, Greenland & $0.824667$ \\
\hline
Threshold $\tau$, DL4GAM & $0.514264$ \\
\hline
\end{tabular}
\end{table}

\begin{table}[!htbp]
\caption{Per-Terrain F1 on DL4GAM for the Ten Configurations of Table~\ref{tab:pooledconfigs}, in the Same Order (Ranked by the Worse of the Two Per-Source F1 Scores). All 98 Combinations of up to Four of the Seven Indices Were Fitted and Evaluated. Each configuration uses its fitted weights and DL4GAM threshold and is scored over all DL4GAM patches, within terrain zones built from the dataset's own layers: clean ice and debris-covered ice each dilated by 100\,m, shadow where mean visible reflectance is below 0.10, and mixed as the $\pm$20\,m band around the glacier outline. Only pixels where all seven indices are computable are scored, so values differ slightly from Fig.~\ref{fig:iou}. The last row gives EAL, the ANDSI\,+\,AGEI score of Equation~\eqref{eq:initialscore} binarized at 0.5, on the same pixels for comparison. The selected configuration is marked with $^{\dagger}$; the best value in each column is in bold, including ties}
\label{tab:indextop10}
\centering
\renewcommand{\arraystretch}{1.2}
\footnotesize
\setlength{\tabcolsep}{2.5pt}
\begin{tabular}{|c|l|c|c|c|c|}
\hline
\textbf{\#} & \textbf{Configuration} & \textbf{Snow} & \textbf{Debris} & \textbf{Shadow} & \textbf{Mixed} \\
\hline
1  & NDSI+NDWI$^{\dagger}$   & 0.910 & 0.729 & \textbf{0.502} & 0.756 \\
\hline
2  & NDSI+ANDSI+NDWI         & 0.910 & 0.729 & \textbf{0.502} & 0.756 \\
\hline
3  & ANDSI+NDWI+NBSI-MS      & 0.911 & 0.766 & 0.227 & 0.755 \\
\hline
4  & NDWI+NBSI-MS            & 0.911 & 0.767 & 0.231 & 0.755 \\
\hline
5  & ANDSI+NBSI-MS           & \textbf{0.914} & 0.767 & 0.342 & 0.762 \\
\hline
6  & NBSI-MS                 & \textbf{0.914} & \textbf{0.770} & 0.359 & 0.763 \\
\hline
7  & NDSI+AGEI+NDWI          & 0.910 & 0.729 & 0.501 & 0.756 \\
\hline
8  & NDSI+ANDSI+AGEI+NDWI    & 0.910 & 0.729 & 0.501 & 0.756 \\
\hline
9  & AGEI+NDWI+NBSI-MS       & 0.913 & 0.750 & 0.445 & 0.764 \\
\hline
10 & ANDSI+AGEI+NDWI+NBSI-MS & 0.913 & 0.749 & 0.443 & 0.764 \\
\hline
-- & EAL (ANDSI+AGEI)        & 0.913 & 0.765 & 0.482 & \textbf{0.767} \\
\hline
\end{tabular}
\end{table}

Per-source test performance is reported in Table~\ref{tab:pooledmetrics}. On held-out Greenland blocks, ASFS achieves a precision of 0.729, recall of 0.689, F1 of 0.709, and IoU of 0.549 against GIMP. The predicted glacier fraction (1.28\%) is close to the reference fraction (1.36\%), indicating similar aggregate class prevalence, although this agreement does not establish spatial correspondence. The same pooled weights achieve an F1 of 0.881 on DL4GAM, indicating that the improved Greenland-domain performance does not coincide with a substantial reduction in performance on the alpine source. The results further indicate that a common decision threshold is inadequate for the two sources under the pooled calibration. Applying the pooled threshold to Greenland increases recall to 0.917 but reduces precision to 0.359 and F1 to 0.516, compared with F1 = 0.709 using the Greenland-specific validation-calibrated threshold; the corresponding F1 difference on DL4GAM is 0.002. Recalibrating the threshold on Greenland validation data therefore improves F1 without any change to the fusion weights. These results motivate source-specific threshold calibration while retaining a shared set of fusion weights. A direct comparison against EAL using identical evaluation pixels is provided in Section~\ref{subsec:fusioncompare}.

\begin{table}[!htbp]
\caption{Test Performance of ASFS by Reference Dataset and Threshold Rule. ``Per-source'' uses the threshold calibrated on that dataset's own validation split; ``shared'' uses one threshold calibrated on the two pooled together. The best value of each metric for each reference dataset is in bold}
\label{tab:pooledmetrics}
\centering
\setlength{\tabcolsep}{2.5pt}
\footnotesize
\begin{tabular}{|l|l|c|c|c|c|c|}
\hline
\textbf{Reference} & \textbf{Threshold} & \textbf{$\tau$} & \textbf{Prec.} &
\textbf{Rec.} & \textbf{F1} & \textbf{IoU} \\
\hline
DL4GAM (Alps)      & per-source & 0.5143 & 0.912 & \textbf{0.852} & \textbf{0.881} & \textbf{0.787} \\
\hline
DL4GAM (Alps)      & shared     & 0.5550 & \textbf{0.927} & 0.836 & 0.879 & 0.784 \\
\hline
GIMP (Greenland)   & per-source & 0.8247 & \textbf{0.729} & 0.689 & \textbf{0.709} & \textbf{0.549} \\
\hline
GIMP (Greenland)   & shared     & 0.5550 & 0.359 & \textbf{0.917} & 0.516 & 0.347 \\
\hline
\end{tabular}
\end{table}

\begin{figure}[!t]
  \centering
  \includegraphics[width=\columnwidth]{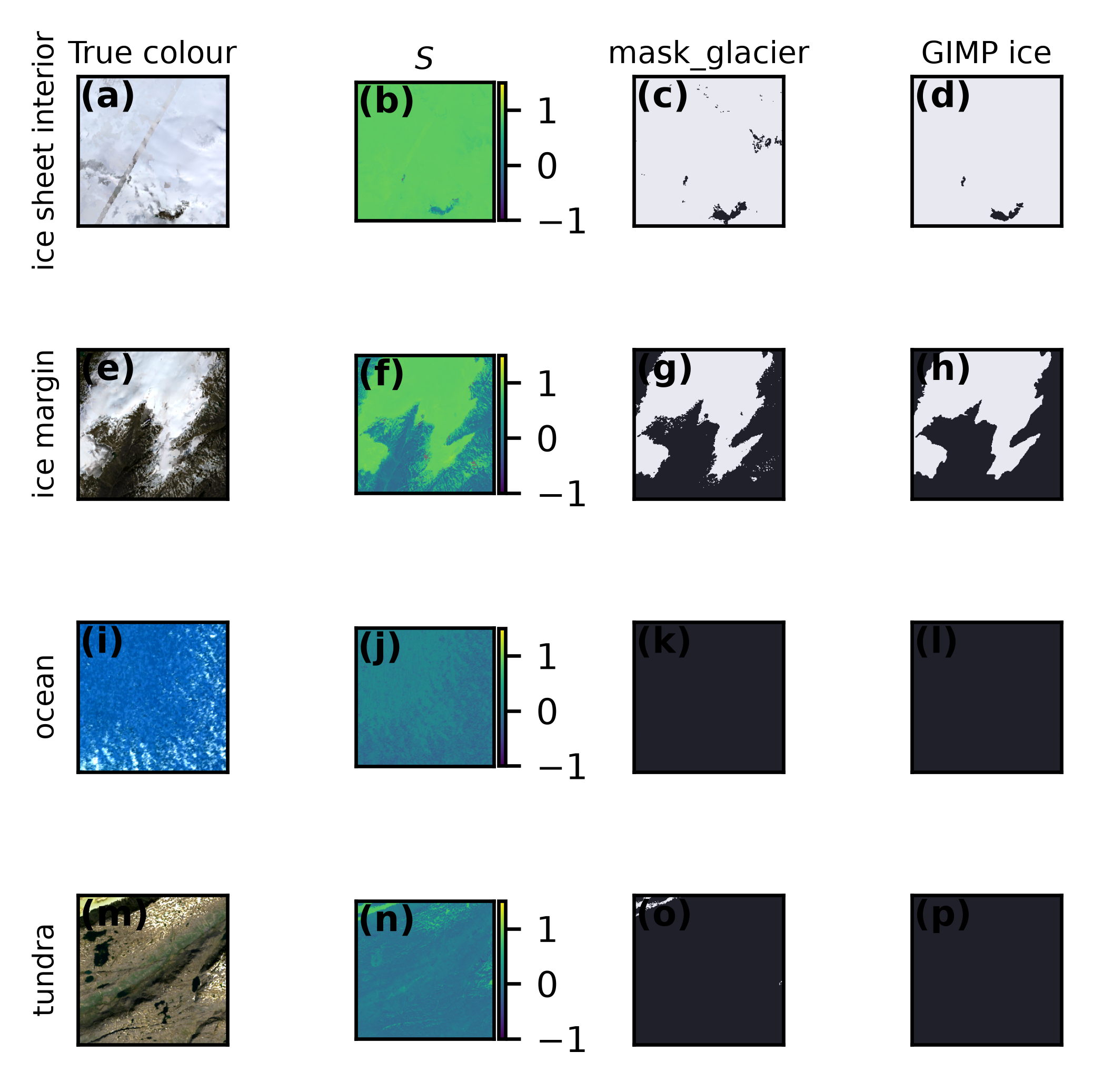}
  \caption{Four representative surface conditions, shown one per row: true-color rendering of the multispectral Landsat~8 composite, fused score $S$, binary pseudo-label \texttt{mask\_glacier}, and the GIMP ice mask mapped onto the same grid by nearest-neighbor index lookup. Patches were selected by their GIMP ice and ocean fractions and require at least 98\% valid pixels; gray denotes no-data. (a)--(d) ice-sheet interior,
  (e)--(h) ice margin, (i)--(l) open water, (m)--(p) tundra.}
  \label{fig:qualitative}
\end{figure}

Fig.~\ref{fig:qualitative} presents the fused scores and resulting binary labels alongside the GIMP reference for four representative surface conditions. The examples illustrate the spatial agreement between the predicted masks and the GIMP reference across the ice-sheet interior and margin. Open water and tundra are generally excluded from the predicted glacier masks. EAL, by contrast, produces markedly more false positives over these non-glacier surfaces, as shown on comparable patches in Fig.~\ref{fig:stagecompare} (Section~\ref{subsec:fusioncompare}).

\subsection{Comparison of ASFS with EAL}
\label{subsec:fusioncompare}

Both rules, the EAL ANDSI\,+\,AGEI score of Equation~\eqref{eq:initialscore} binarized at $0.5$ by Equation~\eqref{eq:initialmask}, and the ASFS NDSI\,+\,NDWI score of Equation~\eqref{eq:pooledscore} binarized at $\tau=0.824667$, were applied to the same Landsat~8 collection and scored against GIMP on the same pixels, so that the comparison reflects the labeling rule alone and not a difference in imagery. The two mask sets share patch filenames and their coordinates differ nowhere.

ASFS is fitted once and then applied to every patch of the Greenland collection to produce GG-PILD; no part of the area of interest is excluded from labeling. Because GIMP is one of the two sources the pooled weights are fitted against, however, scoring the masks against GIMP everywhere would partly measure the rule on pixels it was fitted to. The comparison is therefore restricted to Greenland regions that the fit never saw. As described in Section~\ref{subsec:pooledfusion}, the Greenland part of the pooled table is split on $1024\times1024$-pixel spatial blocks of the EPSG:3413 grid (about 30.7\,km on a side) rather than on individual pixels, because patches overlap at a 64-pixel stride and a pixel-level split would place near-identical pixels on both sides of the split boundary. The 27 blocks assigned to the test split (5,946 patches) contribute neither to the fitted weights nor to the threshold, which is calibrated on the validation blocks. EAL saw no Greenland data at all during its development, so these blocks are unseen by both.

Three controls define which pixels are scored. First, only these held-out blocks are used. Second, the two rules judge validity differently, since EAL also rejects pixels where $\mathrm{SR\_B3}+\mathrm{SR\_B4}\leq0$. A pixel is scored only if both rules consider it valid and the GIMP mosaic covers it. Third, statistics come from the center $64\times64$ of each patch, which at the 64-pixel stride tiles the area of interest exactly once and so counts no pixel twice.

These pixels are not the ones used to calibrate ASFS, which was fitted on a per-patch sample. The ASFS scores here will therefore not match Table~\ref{tab:pooledmetrics}, and neither set supersedes the other: this section measures the two rules against each other, while Table~\ref{tab:pooledmetrics} reports ASFS under its own protocol.

\begin{figure}[!tbp]
  \centering
  \includegraphics[width=\columnwidth]{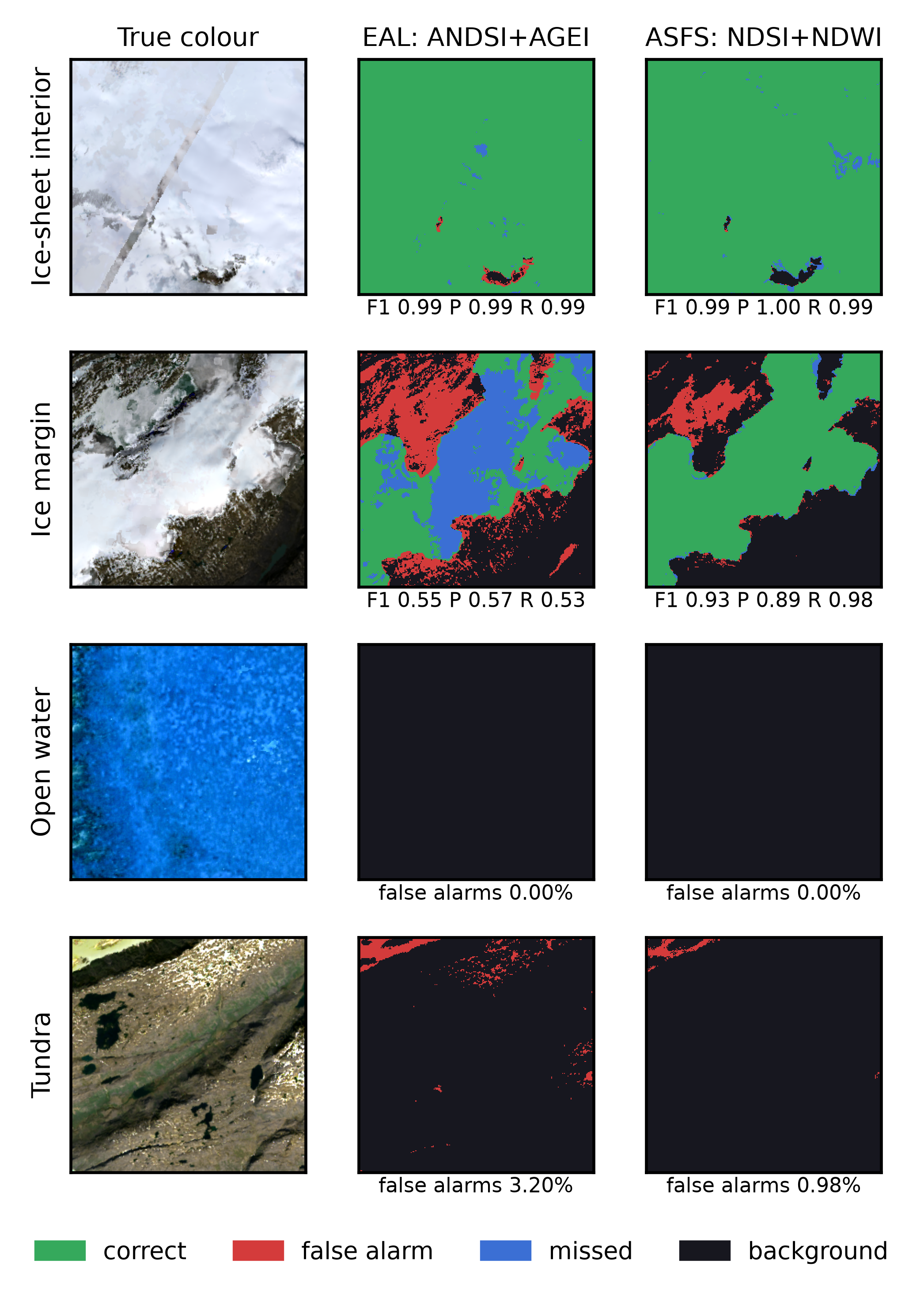}
  \caption{Both fusion stages on identical Greenland patches, scored against the GIMP ice mosaic. Columns: true-color rendering of the multispectral Landsat~8 composite, EAL, and ASFS. Rows: ice-sheet interior, ice margin, open water and tundra, selected by GIMP ice and ocean fraction with at least 98\% valid pixels. Green denotes correctly detected ice, red a false alarm, blue missed ice, and dark gray correctly rejected background. Only pixels valid under both rules and covered by GIMP are scored, so the two mask columns are directly comparable. Annotations give F1 where the reference carries ice, and the false-alarm rate on open water and tundra, where it carries none. The margin row is where the stages differ most, F1 rising from 0.55 to 0.93.}
  \label{fig:stagecompare}
\end{figure}

Results are given in Table~\ref{tab:fusioncompare}. ASFS increases precision from 0.156 to 0.786 (approximately fivefold) while also increasing recall from 0.694 to 0.894, indicating that the improvement is accompanied by gains in both precision and recall. The difference in predicted glacier prevalence provides an additional indication of the reduction in false-positive labeling: EAL labels 10.71\% of pixels as glacier compared with a reference fraction of 2.40\%, corresponding to approximately 4.5 times the reference glacier prevalence, whereas ASFS labels 2.73\%. Most of the reduction in predicted glacier area occurs over open water. Among pixels classified as ocean by GIMP, 10.1\% are labeled as glacier by EAL compared with 0.15\% by ASFS, corresponding to an approximately 67-fold reduction. This reduction is consistent with the negative NDWI coefficient, which assigns lower fused scores to pixels with higher NDWI values and may contribute to the suppression of water-related false positives. Fig.~\ref{fig:stagecompare} shows the same contrast qualitatively on four representative surfaces.

The two rules show limited spatial overlap, with an IoU of 0.18. Moreover, 8.0\% of all pixels are labeled positive only by EAL, compared with 0.7\% labeled positive only by ASFS. Thus, the ASFS predictions are largely contained within the regions identified by EAL, with substantially less positive area rather than a similarly sized mask in different locations. The same reduction in positive coverage is evident at the patch level: 12.7--16.0\% of patches contain no positive pixels under EAL, compared with 50.8--66.9\% under ASFS. This increased patch-level sparsity creates a stronger class-imbalance issue for the subsequent supervised segmentation experiments and will require explicit class weighting in any supervised use of these labels.

Performance is markedly higher on the 2020 blocks (F1 = 0.912) than on the 2015 blocks (F1 = 0.619). The held-out 2015 blocks contain 1.12\% ice compared with 3.28\% in 2020, so the lower prevalence increases the precision penalty associated with a fixed number of false positives. Recall is, in fact, higher in 2015 (0.905 versus 0.891), indicating that the lower F1 is primarily associated with reduced precision. The decision threshold was calibrated on Greenland validation data pooled across both epochs and was fixed for the held-out evaluation; therefore, the difference reflects the performance observed for the respective held-out block populations rather than separate year-specific threshold tuning.

\begin{table}[!htbp]
\caption{EAL and ASFS Evaluated Against GIMP on Identical Held-Out Greenland Pixels (Section~\ref{subsec:fusioncompare}). Positive share is the percentage of common valid pixels labeled glacier; the reference ice share is 1.12\% for 2015, 3.28\% for 2020 and 2.40\% combined. Ocean FPR (false-positive rate) is the percentage of GIMP ocean pixels labeled glacier. The best value in each block set is in bold; for positive share, the best value is the one closest to the reference}
\label{tab:fusioncompare}
\centering
\setlength{\tabcolsep}{2pt}
\footnotesize
\begin{tabular}{|l|c|c|c|c|c|c|}
\hline
\textbf{Stage} & \textbf{\shortstack{Positive\\share (\%)}} & \textbf{Precision} &
\textbf{Recall} & \textbf{F1} & \textbf{IoU} & \textbf{\shortstack{Ocean\\FPR (\%)}} \\
\hline
\multicolumn{7}{|l|}{\textit{2015 held-out blocks}} \\
\hline
EAL & 10.24 & 0.059 & 0.538 & 0.106 & 0.056 & 8.18 \\
\hline
ASFS  & \textbf{2.15} & \textbf{0.471} & \textbf{0.905} & \textbf{0.619} & \textbf{0.449} & \textbf{0.17} \\
\hline
\multicolumn{7}{|l|}{\textit{2020 held-out blocks}} \\
\hline
EAL & 11.03 & 0.217 & 0.731 & 0.335 & 0.201 & 11.33 \\
\hline
ASFS  & \textbf{3.13} & \textbf{0.934} & \textbf{0.891} & \textbf{0.912} & \textbf{0.838} & \textbf{0.14} \\
\hline
\multicolumn{7}{|l|}{\textit{Both years}} \\
\hline
EAL & 10.71 & 0.156 & 0.694 & 0.254 & 0.146 & 10.15 \\
\hline
ASFS  & \textbf{2.73} & \textbf{0.786} & \textbf{0.894} & \textbf{0.836} & \textbf{0.718} & \textbf{0.15} \\
\hline
\end{tabular}
\end{table}

\begin{figure*}[!t]
  \centering
  \includegraphics[width=0.85\textwidth]{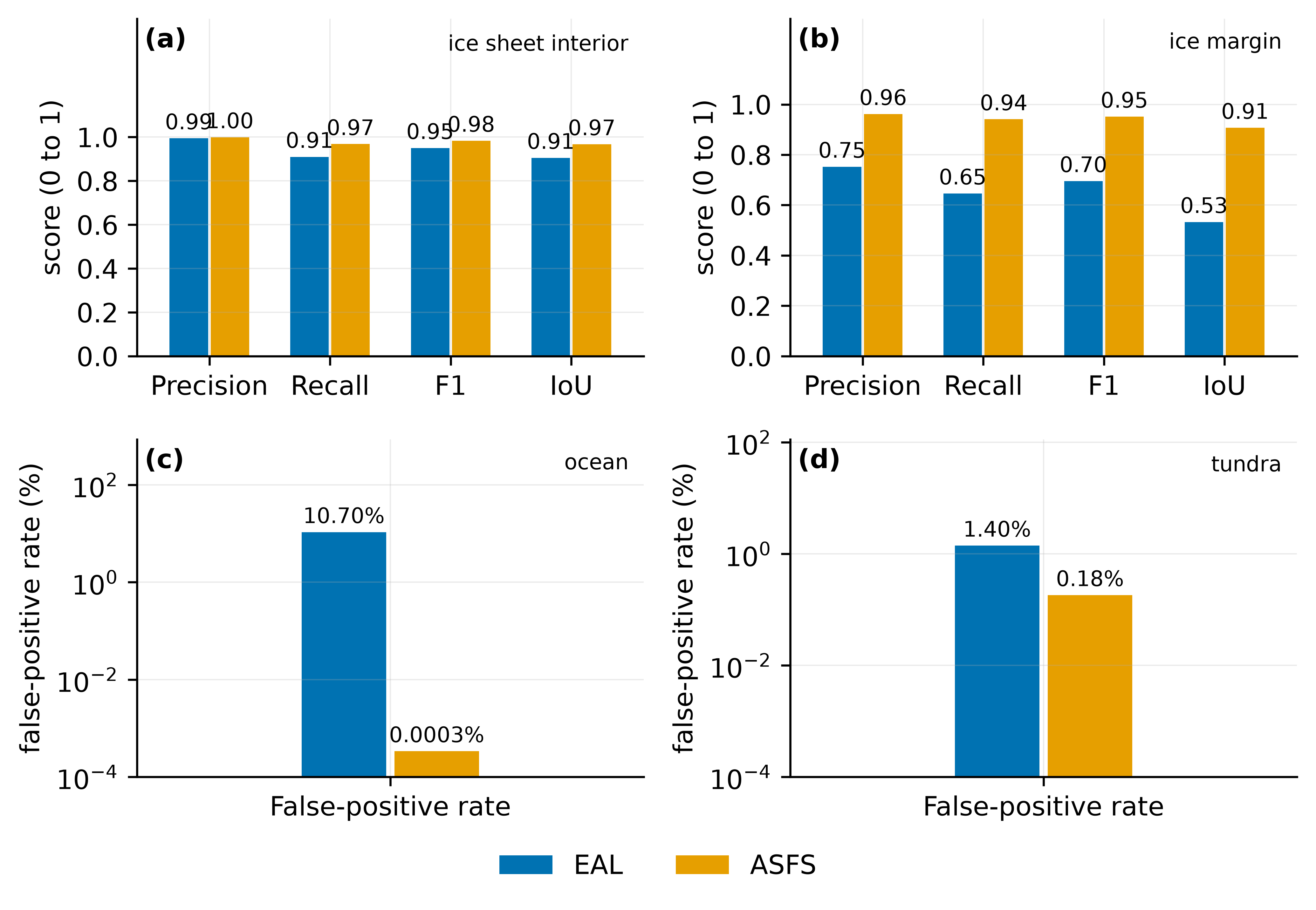}
  \caption{EAL (ANDSI\,+\,AGEI) and ASFS (NDSI\,+\,NDWI) scored against the GIMP ice-sheet mosaic on identical pixels, across the held-out Greenland blocks, stratified by surface condition (a) ice-sheet interior, 26 patches; (b) ice margin, 76; (c) open water, 1{,}985; (d) tundra, 383. For surface classes without sufficient reference ice pixels to compute recall-based metrics, only the false-positive rate is reported, using a logarithmic scale. In (a) the background class contains only 658 pixels, so the false-positive rate, whose denominator is that negative class, rests on few samples; precision has a different denominator---the number of predicted positives---and is affected only through the small number of false positives the background class can contribute.}
  \label{fig:surfacemetrics}
\end{figure*}

\begin{figure*}[!t]
  \centering
  \includegraphics[width=0.75\textwidth]{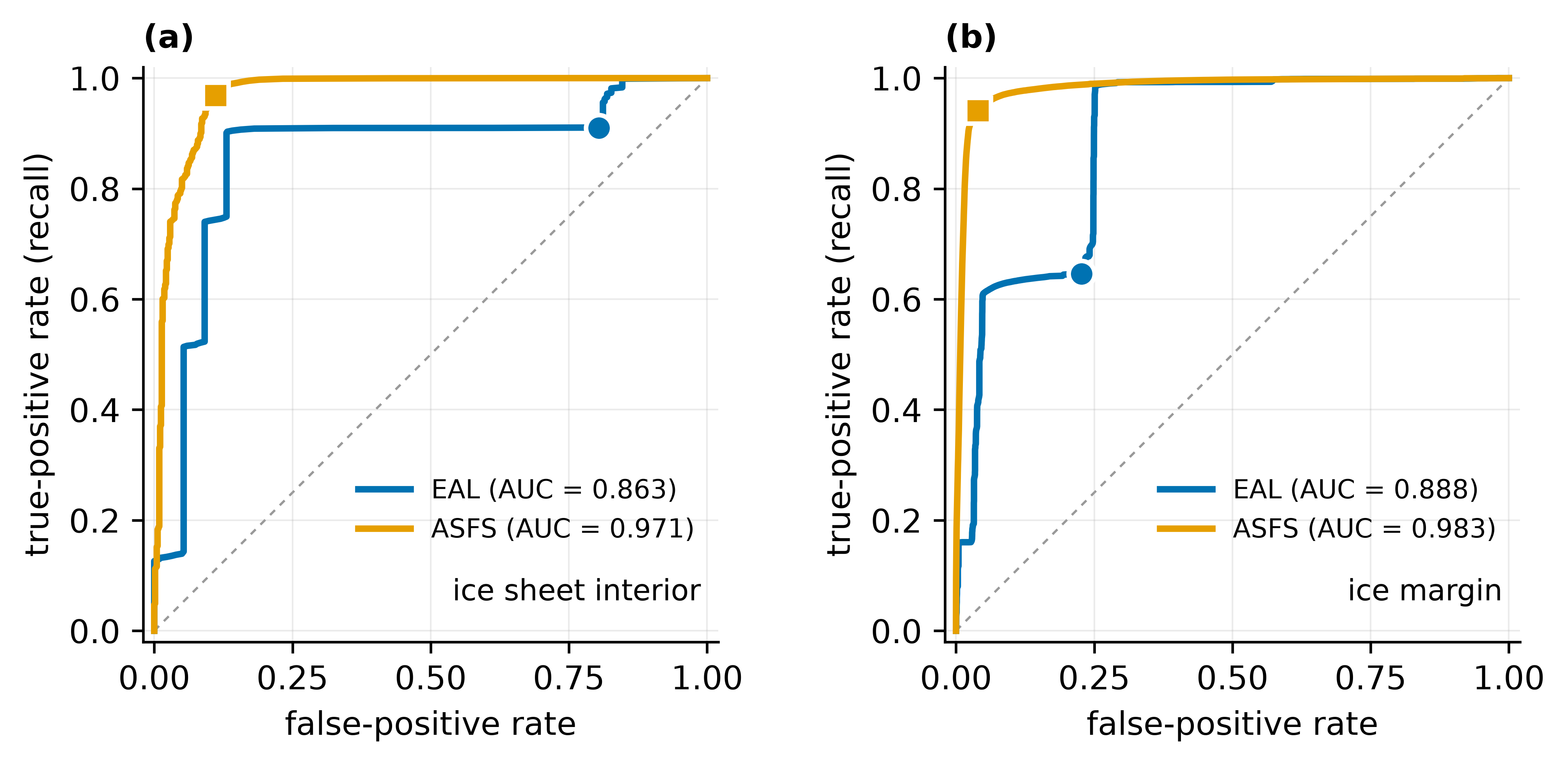}
  \caption{Receiver operating characteristics of the two continuous fused scores against GIMP on the held-out blocks, for the surfaces carrying both classes: (a) ice-sheet interior, (b) ice margin. Markers give each rule's own operating point, at thresholds $0.5$ and $0.824667$; the diagonal is the no-skill reference. The ASFS score is $S$ of Equation~\eqref{eq:pooledscore}.}
  \label{fig:surfaceroc}
\end{figure*}

Fig.~\ref{fig:surfacemetrics} resolves the same comparison by surface type. On the ice-sheet interior, the two rules perform similarly, although ASFS recovers a larger fraction of the reference glacier pixels, with recall increasing from 0.910 to 0.968 and F1 from 0.950 to 0.983. The largest difference on glacier-covered surfaces occurs at the margin, where F1 increases from 0.695 to 0.951 and IoU from 0.533 to 0.907. Both precision and recall increase, indicating that the improvement is not accompanied by a precision--recall trade-off. The difference is substantially larger over ice-free surfaces. Among 8.04 million open-water pixels, EAL labels 860,653 as glacier, compared with 27 for ASFS; among 1.57 million tundra pixels, the corresponding counts are 21,992 and 2,847. Fig.~\ref{fig:surfaceroc} further shows improved score discrimination without relying on a particular decision threshold: AUC increases from 0.863 to 0.971 on the interior and from 0.888 to 0.983 at the margin.

\subsection{Analytical Comparison of DL4GAM and GIMP Supervision}
\label{subsec:dl4gamgimp}

The two supervision sources are complementary rather than interchangeable, and their differing characteristics help explain both the limited transferability of the DL4GAM-only rule and the behavior of ASFS. DL4GAM provides dense expert delineations of individual glaciers, including debris-covered and shadowed margins, but its glacier-centered patch sampling results in limited representation of non-glacier backgrounds: ice occupies 35.8\% of its pixels, while ocean, sea ice, and extensive seasonal snow are not substantially represented. GIMP provides ice-sheet extent over the target area and on the same spatial grid, with substantial representation of ocean, fjord, and tundra surfaces, but delineates the ice sheet as a continuous land-ice extent rather than individual glacier boundaries and contains only 2.3\% ice pixels in the sampled pooled table, and 2.40\% over the held-out blocks of Section~\ref{subsec:fusioncompare}. Thus, DL4GAM provides more detailed glacier-boundary supervision, whereas GIMP provides broader representation of the target-domain background and class prevalence.

This asymmetry is visible in the configuration ranking. The leading configurations all score within 0.004 of F1 $=0.88$ on DL4GAM, because within a glacier-centered crop the distinction between detecting snow and detecting glacier ice is largely immaterial: the two surfaces are spectrally near-identical and coextensive. Over a full Greenland tile they are not, and across the ten leading configurations GIMP F1 spreads from 0.54 to 0.71. NBSI-MS, which acts as a general snow detector, appears in six of the ten but trails the selected fusion by about 0.1 in GIMP F1, while the retained NDWI term suppresses the open water that DL4GAM never presents.

A second asymmetry concerns computability rather than accuracy. AGEI is computable on only 73.8\% of GIMP ice pixels, compared with 93.5\% for configurations that exclude it, with the missing pixels concentrated in dark, heavily shadowed ice. Its absence from the selected configuration therefore reflects not only its discriminative performance but also its limited coverage over shadowed surfaces, which reduces the amount of target-domain ice available to the fusion model.

Neither source captures all of the supervision characteristics required by the target task. Fitting on DL4GAM alone produces a configuration that performs well on the alpine source but transfers poorly to Greenland, while GIMP alone does not provide the same level of boundary detail for individual glaciers. Pooling the two sources with equal pixel counts combines the broader target-domain coverage of GIMP with the detailed glacier delineations provided by DL4GAM, while source-calibrated thresholds account for differences in score distributions and ice prevalence. A consequence of this approach is that the decision threshold must be recalibrated when applying the fusion to a new domain with substantially different class prevalence or score distributions.

\subsection{Characteristics of GG-PILD}
\label{subsec:datasetchar}

\begin{figure}[!t]
  \centering
  \includegraphics[width=\columnwidth]{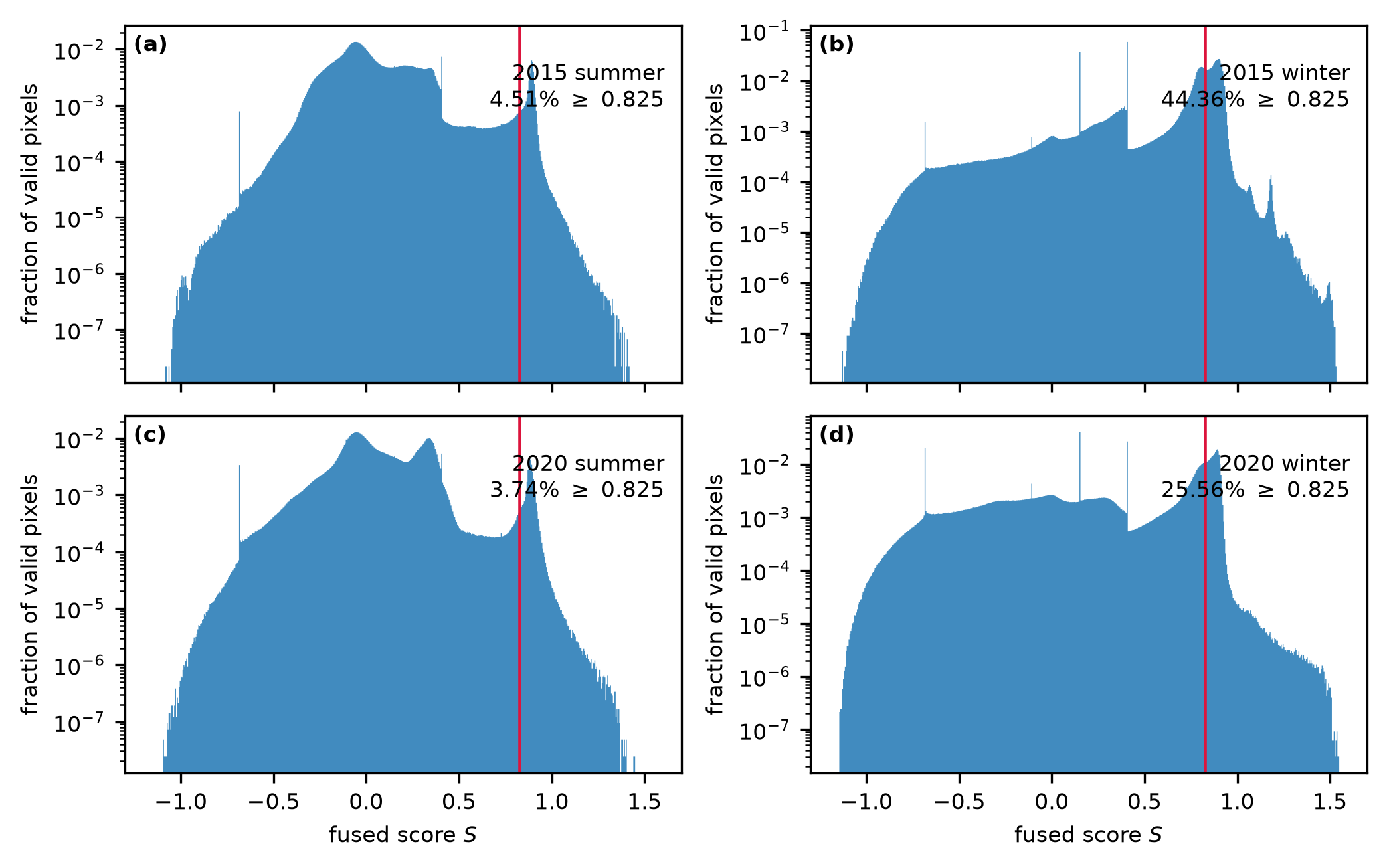}
  \caption{Distribution of the fused score $S$ over valid pixels, normalized per
  set, logarithmic vertical scale: (a) 2015 summer, (b) 2015 winter,
  (c) 2020 summer, (d) 2020 winter. The vertical line is the Greenland threshold
  $\tau=0.824667$ and the annotation gives the share of valid pixels above it.
  Accumulated over the center $64\times64$ of each patch, which tiles the area of
  interest exactly once at the 64\,px patch stride, so no pixel is counted twice.}
  \label{fig:scorehist}
\end{figure}

\begin{figure}[!t]
  \centering
  \includegraphics[width=\columnwidth]{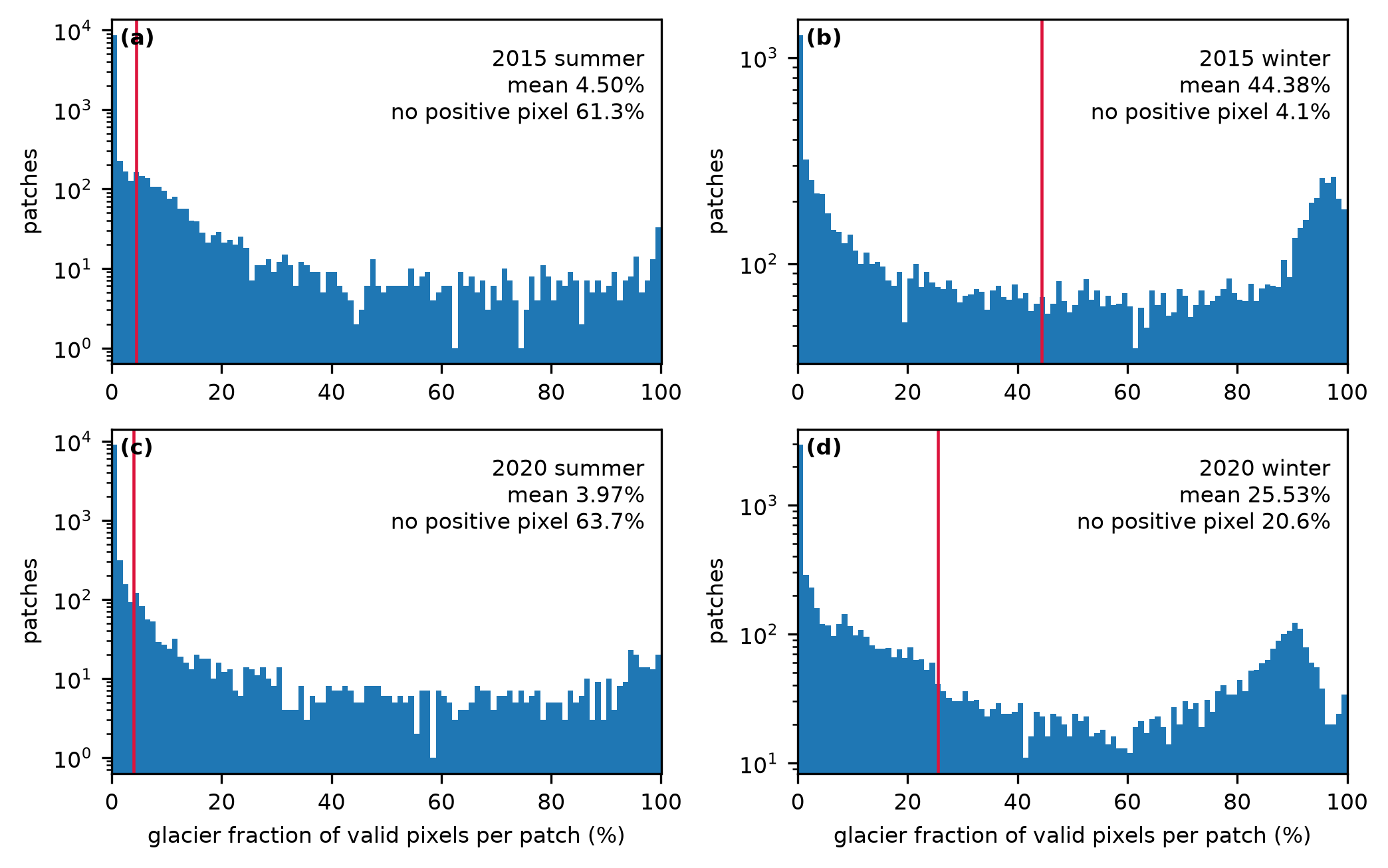}
  \caption{Glacier fraction of valid pixels per patch, computed over the full
  $256\times256$ patch, logarithmic vertical scale: (a) 2015 summer,
  (b) 2015 winter, (c) 2020 summer, (d) 2020 winter. The vertical line is the set
  mean; annotations give the mean and the share of patches containing no positive
  pixel.}
  \label{fig:patchfrac}
\end{figure}

ASFS was applied to all four year--season composites, producing the 40{,}836 labeled patches of GG-PILD. The summer score distribution (Fig.~\ref{fig:scorehist}) is broad and unimodal, with the decision threshold located on its upper shoulder; 3.74--4.51\% of valid pixels exceed the threshold. In winter, the score distribution shifts substantially toward higher values, with 25.56--44.36\% of pixels exceeding the same threshold. This shift is consistent with the seasonal response of the spectral indices: the threshold is calibrated using summer conditions, while the indices can produce high scores for snow-covered surfaces. Consequently, seasonal snow outside the ice sheet may contribute to the increased winter positive fraction. The winter masks are therefore treated as low-confidence outputs and are not evaluated against GIMP, whose reference product represents ice-sheet extent rather than seasonal snow cover.
Per-patch label density (Fig.~\ref{fig:patchfrac}) is strongly bimodal: most patches contain no positive pixel at all (61.3\% and 63.7\% for the two summers, 4.1\% and 20.6\% for the two winters, as a share of patches containing at least one valid pixel), while a smaller mode near complete cover corresponds to patches interior to the ice sheet. The summer sets are therefore heavily background-dominated at both pixel and patch level, which the supervised experiments of Section~\ref{subsec:experiments} do not compensate for; explicit class weighting is left to future work.

\begin{figure}[!t]
  \centering
  \includegraphics[width=\columnwidth]{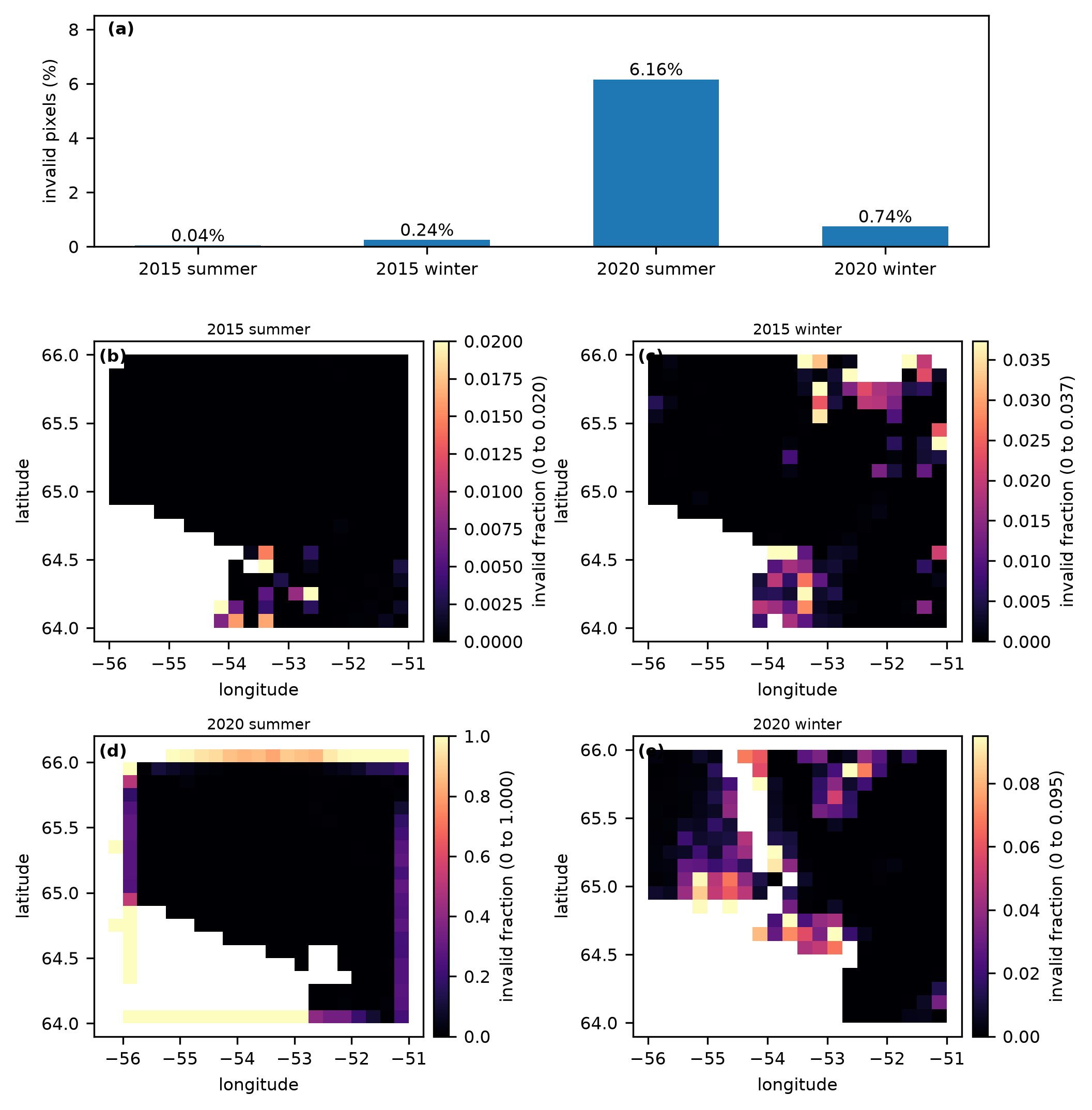}
  \caption{Data coverage of the delivered masks. (a) Share of pixels flagged
  invalid per year--season. (b)--(e) The same quantity on a
  $0.10^\circ\times0.25^\circ$ grid for 2015 summer, 2015 winter, 2020 summer and
  2020 winter, each patch placed at the median of its finite coordinates. Pixels
  cannot be binned individually, because a pixel is invalid where a reflectance
  band is absent and the exported coordinates are then usually absent too. Each
  map is stretched to its own 98th percentile, given in its color bar; white
  cells contain no patch centers.}
  \label{fig:validcov}
\end{figure}

Data coverage (Fig.~\ref{fig:validcov}) is near-complete for three of the four sets, with 0.04--0.74\% of pixels marked invalid, but reaches 6.16\% for summer 2020. The affected pixels are concentrated in complete patches around the perimeter of the area of interest rather than being distributed throughout the composites, consistent with incomplete composite coverage in these regions. Because \texttt{mask\_valid} distinguishes unavailable pixels from non-glacier background, they are excluded from the loss rather than treated as negative samples.

\subsection{Scope: Summer Composites}
\label{subsec:winterlimit}

The fusion is fitted, calibrated and evaluated on summer composites, and the winter composites are released with GG-PILD but excluded from training and evaluation. Three distinct effects make the winter labels unreliable, and they compound.

The first is radiometric. The winter composite window (15 February to 15 April)
is bounded by polar darkness at one end and melt onset at the other, so at
64--66$^\circ$N it necessarily contains acquisitions at low solar elevation, and
no solar-elevation filter is applied during export. Landsat Collection~2 Level-2
surface reflectance saturates over bright snow under these conditions: the
scaling $\mathrm{DN}\times0.0000275-0.2$ maps the maximum digital number to
1.602, above the physical maximum of unity. A band exceeds unity on 27.5\% and
32.9\% of pixels in the two winter sets, against 0.95\% and 0.29\% in the two
summer sets.

The second is compositional, and it determines what those saturated pixels
actually are. In summer they are overwhelmingly glacier: 99.2\% and 92.1\% of
them fall inside the GIMP ice extent. In winter they are not, at 10.8\% and
2.2\%. The same radiometric signature therefore corresponds to persistent ice in
summer and to seasonal snow and fjord sea ice in winter.

The third is definitional, and it is the one that cannot be removed by better
preprocessing. An NDSI-led rule responds to any snow signature. Over summer
composites in this region that signature nearly coincides with persistent land
ice, which is what makes the pseudo-labels usable. Over winter composites it does
not, because seasonal snow covers the tundra beyond the ice margin. The
consequence is direct: the winter masks label 44.4\% and 25.6\% of valid pixels as ice, accumulated over the center $64\times64$ of each patch, against a reference ice share of a few percent. EAL is no better, at 63.8\% and 51.3\%, so this is a property of spectral snow detection in winter rather than of any particular index combination.

For the same reason, the discrepancy cannot be quantified against GIMP, which
maps ice-sheet extent rather than snow cover: over winter composites 76\% of land
pixels carry a snow signature that GIMP does not label as ice, approximately six
times the true ice area, against 2.9\% in summer. Establishing winter accuracy
would require a reference that distinguishes seasonal snow from snow-covered
glacier ice, which neither GIMP nor an annotation protocol using the same
persistent-ice definition can provide. We therefore report summer results and
leave winter validation to future work.

\subsection{Supervised Segmentation Performance}
\label{subsec:supervised}
Table~\ref{tab:temporal_generalization} reports how closely the models reproduce the pseudo-labels
in each year and season. On summer test patches both architectures reproduce them closely, with an
F1 of 0.955 and 0.960 for SegFormer trained on summer only and on all seasons, and
0.991 and 0.995 for U-Net. Training on all seasons does not reduce summer agreement;
it raises it slightly (by +0.005 for SegFormer, 95\% CI [+0.004, +0.017], and +0.004 for
U-Net, [+0.003, +0.013]). Models trained on summer only transfer to winter with a drop: their winter F1
is 0.918 (SegFormer) and 0.970 (U-Net), against 0.939 and 0.993 for the
all-season models, a difference of +0.021 [+0.014, +0.032] and +0.023 [+0.015, +0.036]. The two
architectures err in opposite directions: the summer-only SegFormer predicts more glacier than the
winter labels contain (precision 0.890, recall 0.947), whereas the summer-only U-Net
predicts less (precision 0.986, recall 0.954). The winter scores should be read
with Section~\ref{subsec:winterlimit} in mind: on the same test ground the pseudo-labels mark 7.5\% of pixels as
glacier in summer but 29.5\% in winter, so in winter they largely map seasonal snow, and winter
F1 measures agreement with that snow-inclusive mask rather than glacier-detection performance.

Table~\ref{tab:spatial_generalization} reports F1 on each of the 9 held-out test areas, none
of which was seen in training in any season. In winter, when glacier-labeled pixels occur in all but
one area, the all-season models reach an F1 of 0.983--0.997 (U-Net) and 0.824--0.973 (SegFormer)
across areas, and the summer-only models 0.929--0.986 and 0.778--0.963. In summer, glacier pixels are
concentrated: one area holds 88\% of all summer glacier pixels and 5 areas have
almost none, so the pooled summer scores mainly describe that area, and their confidence intervals in
Table~\ref{tab:temporal_generalization} are correspondingly wide. In the summer areas with enough glacier
to score, F1 is 0.957--0.997 for the all-season U-Net and 0.807--0.979 for the all-season
SegFormer, with the lowest values where glacier covers only a few percent of an area, where the errors
along a short glacier boundary weigh more. U-Net agrees more closely with the pseudo-labels than
SegFormer throughout; SegFormer predicts at a quarter of the input resolution, so it cannot follow the
pixel-level boundaries of the labels as closely. This does not establish that U-Net is more accurate,
because both are evaluated against the pseudo-labels.

\begin{table*}[!t]
\caption{Temporal/Seasonal Generalization: Agreement of the Supervised Models with the GG-PILD Pseudo-Labels by Test Year and Season}
\label{tab:temporal_generalization}
\centering
\setlength{\tabcolsep}{4pt}
\footnotesize
\begin{tabular}{|l|l|l|c|c|c|c|c|}
\hline
\textbf{Model} & \textbf{Trained on} & \textbf{Test set} & \textbf{Prec.} & \textbf{Rec.} & \textbf{F1} &
\textbf{F1 95\% CI} & \textbf{IoU} \\
\hline
SegFormer & Summer & Summer 2015 & 0.944 & 0.952 & 0.948 & [0.796, 0.976] & 0.901 \\
 &  & Summer 2020 & 0.955 & 0.975 & 0.965 & [0.617, 0.973] & 0.932 \\
 &  & Summers & 0.949 & 0.962 & 0.955 & [0.781, 0.975] & 0.914 \\
 &  & Winter 2015 & 0.895 & 0.961 & 0.927 & [0.840, 0.963] & 0.864 \\
 &  & Winter 2020 & 0.883 & 0.926 & 0.904 & [0.787, 0.953] & 0.825 \\
 &  & Winters & 0.890 & 0.947 & 0.918 & [0.866, 0.947] & 0.848 \\
 &  & All seasons & 0.901 & 0.950 & 0.925 & [0.865, 0.954] & 0.860 \\
\hline
SegFormer & All seasons & Summer 2015 & 0.953 & 0.952 & 0.953 & [0.807, 0.980] & 0.909 \\
 &  & Summer 2020 & 0.968 & 0.972 & 0.970 & [0.626, 0.978] & 0.941 \\
 &  & Summers & 0.959 & 0.961 & 0.960 & [0.799, 0.979] & 0.923 \\
 &  & Winter 2015 & 0.943 & 0.956 & 0.949 & [0.891, 0.974] & 0.904 \\
 &  & Winter 2020 & 0.917 & 0.931 & 0.924 & [0.829, 0.964] & 0.858 \\
 &  & Winters & 0.932 & 0.945 & 0.939 & [0.897, 0.961] & 0.885 \\
 &  & All seasons & 0.938 & 0.948 & 0.943 & [0.894, 0.965] & 0.892 \\
\hline
U-Net & Summer & Summer 2015 & 0.993 & 0.987 & 0.990 & [0.955, 0.994] & 0.981 \\
 &  & Summer 2020 & 0.995 & 0.989 & 0.992 & [0.877, 0.993] & 0.983 \\
 &  & Summers & 0.994 & 0.988 & 0.991 & [0.943, 0.994] & 0.982 \\
 &  & Winter 2015 & 0.986 & 0.954 & 0.970 & [0.925, 0.985] & 0.941 \\
 &  & Winter 2020 & 0.987 & 0.955 & 0.970 & [0.926, 0.986] & 0.943 \\
 &  & Winters & 0.986 & 0.954 & 0.970 & [0.954, 0.980] & 0.942 \\
 &  & All seasons & 0.988 & 0.961 & 0.974 & [0.956, 0.984] & 0.950 \\
\hline
U-Net & All seasons & Summer 2015 & 0.995 & 0.994 & \textbf{0.995} & [0.965, 0.997] & 0.989 \\
 &  & Summer 2020 & 0.996 & 0.995 & \textbf{0.995} & [0.876, 0.997] & 0.991 \\
 &  & Summers & 0.995 & 0.995 & \textbf{0.995} & [0.952, 0.997] & 0.990 \\
 &  & Winter 2015 & 0.993 & 0.994 & \textbf{0.993} & [0.987, 0.997] & 0.987 \\
 &  & Winter 2020 & 0.992 & 0.993 & \textbf{0.992} & [0.982, 0.996] & 0.985 \\
 &  & Winters & 0.993 & 0.993 & \textbf{0.993} & [0.989, 0.995] & 0.986 \\
 &  & All seasons & 0.993 & 0.994 & \textbf{0.993} & [0.988, 0.996] & 0.987 \\
\hline
\end{tabular}

\vspace{2pt}
\parbox{\textwidth}{\footnotesize Every model is scored on every season of the same test set (4{,}731 patches:
1{,}173 Summer 2015, 1{,}150 Summer 2020, 1{,}185 Winter 2015, 1{,}223 Winter 2020), including the
summer-only models on winter. Metrics are pooled over all valid pixels (\texttt{mask\_valid}\,$=1$) of a test set;
for the glacier class, F1 equals the Dice coefficient. Confidence intervals resample whole 30\,km test areas
(2{,}000 draws). The scores measure agreement with the pseudo-labels, not accuracy against independent ground truth.}
\end{table*}

\begin{table*}[!t]
\caption{Spatial Generalization: F1 of the Supervised Models on Each Held-Out 30\,km Test Area. The best F1 in each area and season is in bold}
\label{tab:spatial_generalization}
\centering
\setlength{\tabcolsep}{3.5pt}
\footnotesize
\begin{tabular}{|l|r|c|c|c|c|c|c|c|c|c|c|}
\hline
 & & \multicolumn{5}{c|}{\textbf{Summers (2015 and 2020)}} & \multicolumn{5}{c|}{\textbf{Winters (2015 and 2020)}} \\
\cline{3-12}
\textbf{Area} & \textbf{Patches} & \textbf{Glacier \%} & \textbf{SF-S} & \textbf{SF-A} & \textbf{UN-S} & \textbf{UN-A} &
\textbf{Glacier \%} & \textbf{SF-S} & \textbf{SF-A} & \textbf{UN-S} & \textbf{UN-A} \\
\hline
Area 1 & 788 & 1.5 & 0.800 & 0.811 & 0.970 & \textbf{0.982} & 14.0 & 0.803 & 0.851 & 0.929 & \textbf{0.986} \\
\hline
Area 2 & 765 & 0.0 & -- & -- & -- & -- & 0.4 & -- & -- & -- & -- \\
\hline
Area 3 & 755 & 0.0 & -- & -- & -- & -- & 46.4 & 0.963 & 0.972 & 0.983 & \textbf{0.996} \\
\hline
Area 4 & 589 & 4.7 & 0.808 & 0.818 & 0.969 & \textbf{0.982} & 14.0 & 0.778 & 0.824 & 0.935 & \textbf{0.983} \\
\hline
Area 5 & 511 & 0.0 & -- & -- & -- & -- & 61.7 & 0.934 & 0.948 & 0.975 & \textbf{0.992} \\
\hline
Area 6 & 479 & 0.0 & -- & -- & -- & -- & 14.1 & 0.879 & 0.898 & 0.957 & \textbf{0.986} \\
\hline
Area 7 & 445 & 57.8 & 0.975 & 0.979 & 0.994 & \textbf{0.997} & 76.2 & 0.959 & 0.973 & 0.986 & \textbf{0.997} \\
\hline
Area 8 & 329 & 1.0 & 0.789 & 0.807 & 0.947 & \textbf{0.957} & 74.9 & 0.917 & 0.942 & 0.964 & \textbf{0.995} \\
\hline
Area 9 & 69 & 0.0 & -- & -- & -- & -- & 43.7 & 0.920 & 0.950 & 0.980 & \textbf{0.994} \\
\hline
All areas & 4{,}731 & 7.5 & 0.955 & 0.960 & 0.991 & \textbf{0.995} & 29.5 & 0.918 & 0.939 & 0.970 & \textbf{0.993} \\
\hline
\end{tabular}

\vspace{2pt}
\parbox{\textwidth}{\footnotesize SF: SegFormer; UN: U-Net; -S: trained on summer only; -A: trained on all seasons.
Test areas are 30\,km squares of the EPSG:3413 grid whose ground was assigned to the test split for all four
composites; no training or validation patch shares a pixel with them.
Glacier\,\%: share of valid pixels labeled glacier. F1 is omitted (--) where less than 0.5\% of the pixels are
labeled glacier, because it would rest on too few glacier pixels. A tenth test area holds a single patch without
valid pixels.}
\end{table*}

Table~\ref{tab:independent} scores the ASFS labels and the two models against references that played no
part in training. On GIMP~2020 over an East Greenland test region (65--67$^\circ$N, 34--40$^\circ$W),
which lies outside the area used to build GG-PILD, SegFormer exceeds its own training labels by 0.025 in
F1 (95\% CI 0.015--0.038, Holm-adjusted $p=0.002$), almost entirely through recall (+0.047) at unchanged
precision, whereas U-Net reproduces the labels ($-0.003$, CI $-0.006$ to $-0.001$). On the DL4GAM test
glaciers, without fine-tuning, both models again slightly exceed the labels (SegFormer +0.021, U-Net
+0.010), but recall stays near 0.6: the Landsat-trained models transfer to Sentinel-2 alpine imagery with
high precision and substantial omission. Each model was trained once (seed 42); the intervals cover the
sampling of test areas, not training variance.

\begin{table}[!t]
\caption{Agreement of ASFS-generated pseudo-labels and predictions from models trained on GG-PILD with two independent reference datasets. Precision, recall, and F1 are reported for the glacier class, with 95\% bootstrap confidence intervals for F1. The highest F1 score for each reference dataset is shown in bold.}
\label{tab:independent}
\centering
\footnotesize
\setlength{\tabcolsep}{3pt}
\begin{tabular}{|l|c|c|c|}
\hline
\textbf{Predictor} & \textbf{F1} & \textbf{Precision} & \textbf{Recall} \\ \hline
\multicolumn{4}{|l|}{\textit{GIMP 2020, East Greenland test region}} \\ \hline
ASFS labels         & 0.939 [0.921, 0.953] & 0.987 & 0.895 \\ \hline
U-Net (31.0\,M)     & 0.936 [0.918, 0.950] & 0.987 & 0.889 \\ \hline
SegFormer (3.7\,M)  & \textbf{0.964} [0.949, 0.975] & 0.987 & 0.941 \\ \hline
\multicolumn{4}{|l|}{\textit{DL4GAM expert outlines, Alps test glaciers}} \\ \hline
ASFS labels         & 0.742 [0.702, 0.775] & 0.993 & 0.593 \\ \hline
U-Net (31.0\,M)     & 0.753 [0.713, 0.785] & 0.990 & 0.607 \\ \hline
SegFormer (3.7\,M)  & \textbf{0.763} [0.724, 0.794] & 0.990 & 0.620 \\ \hline
\end{tabular}

\vspace{2pt}
\parbox{\columnwidth}{\footnotesize The East Greenland test region holds 577 patches with ice in 58 squares; the Alps test set holds 399 glaciers, evaluated without fine-tuning. Both models are trained on the summer composites of GG-PILD only.
Intervals resample 30\,km squares (Greenland) or glaciers (Alps), 2{,}000 draws. DL4GAM inputs are Sentinel-2 Level-1C reflectance; the Greenland models were trained on Landsat~8 surface reflectance.}
\end{table}

\subsection{Discussion}

This study proposes a physics-informed spectral-fusion algorithm for glacier segmentation from remote-sensing imagery. The algorithm integrates physically interpretable spectral indices and uses an automatic fusion-selection mechanism to identify suitable combinations and determine their relative contributions to glacier delineation. Unlike approaches that rely on a predefined index or manually specified combination, the proposed mechanism systematically evaluates candidate configurations against labeled reference datasets. Through this process, the NDSI\,+\,NDWI combination was automatically selected as the most effective configuration in the evaluated setting. Its selection highlights the complementary information captured by the two indices, with NDSI providing snow- and ice-related spectral information and the negative NDWI contribution helping suppress water-related false positives. The comparison with EAL further illustrates the importance of this automatic selection: although the empirically configured approach performs reasonably on the alpine source, it does not transfer effectively to Greenland, where it classifies 10.1\% of open-water pixels as glacier. These findings indicate that the effectiveness of physics-informed spectral segmentation depends not only on the physical properties represented by individual indices but also on how their information is combined and calibrated for the target environment.

We further applied the proposed algorithm to Landsat~8 imagery collected over West Greenland to establish a large-scale automated annotation framework. This application generated GG-PILD, comprising 40,836 patches of \(256\times256\) pixels from summer and winter observations in 2015 and 2020. Each patch includes a binary glacier pseudo-label, a continuous fusion score, and a valid-data mask. The resulting dataset provides spatially distributed training annotations across multiple years and seasonal conditions, addressing the limited availability of pixel-level glacier labels for large-scale Arctic segmentation studies.
The supervised experiments demonstrate that the pseudo-labels generated by the proposed algorithm can be learned by different segmentation architectures. U-Net achieves higher agreement with the generated labels than SegFormer on the evaluated summer test patches, with F1 scores of 0.991 and 0.955, respectively. However, the comparison against the independent GIMP reference reveals a different pattern: SegFormer achieves an F1 score of 0.964 over the East Greenland 2020 test region, compared with 0.936 for U-Net and 0.939 for the original ASFS pseudo-labels (Table~\ref{tab:independent}). This difference may be related to the distinct architectural characteristics of the two models. U-Net uses a convolutional encoder--decoder architecture with skip connections that preserve and combine spatial information across multiple resolutions. This structure is effective at recovering local features and fine spatial details, which may contribute to its closer reproduction of the generated pseudo-labels. In contrast, SegFormer employs a hierarchical transformer encoder based on self-attention, enabling the model to integrate information across spatially separated regions and capture broader contextual relationships. Such contextual representations may be beneficial for glacier segmentation, where the distinction between glacier ice, seasonal snow, water, exposed terrain, and shadow can depend on the spatial relationships among surrounding pixels rather than on local spectral characteristics alone. Its lightweight MLP decoder combines multiscale features for segmentation. These architectural differences may help explain why SegFormer achieves stronger agreement with GIMP in the reported evaluation, despite its lower agreement with the pseudo-labels. Nevertheless, the observed difference should be interpreted in the context of the evaluated region and reference dataset; further experiments are needed to establish whether the advantage consistently holds across geographical regions and seasonal conditions.

\section{Conclusion and Future Work} 
\label{sec:conclusion}

This study addressed the challenges of glacier segmentation in remote-sensing imagery, particularly under variable environmental and seasonal conditions and in the context of limited pixel-level annotations. We proposed a physics-informed spectral-fusion algorithm incorporating Autonomous Spectral-Index Fusion Selection (ASFS), which automatically identifies suitable combinations of spectral indices for distinguishing glacier from non-glacier surfaces. The proposed algorithm was evaluated against independent reference datasets and subsequently applied to Landsat~8 imagery over West Greenland to generate the Greenland Glacier Physics-Informed Pseudo-Labeled Dataset (GG-PILD). U-Net and SegFormer models were then trained on the generated pseudo-labels to assess their learnability and support their use in downstream glacier segmentation.

No single spectral index consistently distinguished glacier surfaces across all evaluated terrain conditions. NDSI maintained high sensitivity to snow and ice but produced false positives over open water, meltwater, and shadowed terrain. ANDSI provided a more conservative response but omitted some glacier pixels, while AGEI reduced water-related false positives but remained less reliable over shadowed and spectrally mixed surfaces. These complementary behaviors highlight both the limitations of individual indices and the potential benefits of combining their spectral information. EAL, which combines ANDSI and AGEI using weights selected through empirical inspection on DL4GAM, achieved the highest F1 scores among its seven evaluated configurations for debris (0.40), shadow (0.30), and mixed terrain (0.43). However, its performance did not transfer effectively to Greenland. It classified 10.71\% of held-out Greenland pixels as glacier, compared with a reference glacier proportion of 2.40\%, and incorrectly labeled 10.1\% of open-water pixels as glacier. This result illustrates that an empirically configured fusion that performs well under one set of surface conditions may not adequately represent the spectral variability of another geographical environment.

To address this limitation, the proposed ASFS mechanism systematically evaluated 98 candidate index configurations using pooled supervision from DL4GAM and GIMP, with decision thresholds calibrated separately for each reference source. The selected NDSI\,+\,NDWI configuration combines snow- and ice-related spectral information with a negative NDWI contribution that suppresses water-related false positives. On the independent test sets, the selected fusion achieved an F1 score of 0.881 on the expert-annotated DL4GAM test set and a precision of 0.786 and recall of 0.894 against GIMP on held-out Greenland spatial blocks. Its predicted glacier proportion of 2.73\% was also close to the 2.40\% reference proportion, while open-water false positives were reduced by approximately 67-fold relative to EAL. These results demonstrate the value of systematically selecting and combining physically interpretable spectral indices rather than relying on a fixed empirical fusion. They also highlight the importance of evaluating and calibrating spectral-fusion methods against representative reference data, particularly when transferring glacier-segmentation approaches from alpine environments to polar coastal regions.

ASFS was applied to 40,836 Landsat~8 patches to generate GG-PILD, providing large-scale glacier pseudo-labels without requiring exhaustive manual delineation while maintaining an interpretable relationship between spectral information and the resulting segmentation. U-Net and SegFormer were trained on the generated labels using spatially disjoint 30\,km ground blocks. Both models achieved high agreement with the pseudo-labels on held-out summer patches, with F1 scores of 0.991 and 0.955, respectively, demonstrating that the generated annotations provide learnable segmentation targets across spatially separated areas. Evaluation against the independent GIMP~2020 reference in an East Greenland region outside the training area further showed that SegFormer achieved an F1 score of 0.964, compared with 0.936 for U-Net and 0.939 for the original ASFS labels. This result highlights the potential of models trained on GG-PILD to achieve strong agreement with independent glacier references. Winter composites are also included in the dataset, providing an additional resource for future research, although their pseudo-labels were not evaluated because of the challenges of distinguishing seasonal snow from snow-covered glacier ice.

Future work will investigate more advanced physics-informed approaches that integrate multispectral observations with environmental variables and physical constraints governing glacier surface properties. Particular attention will be given to challenging conditions, such as winter, when seasonal snow, low illumination, and changing surface characteristics complicate glacier delineation. By embedding this domain knowledge into the segmentation process, the aim is to develop more adaptable methods that can generate reliable glacier annotations with reduced dependence on expert labeling, including under conditions where conventional spectral approaches are less reliable.

\section*{Author Contributions} 
Conceptualization: Z. Sadeghi; 
Methodology: Z. Sadeghi;  
Software: N. Nubah, R. Hossain, D. Soach, J. Metallic, M. Hamdule, J. Raj; 
Validation: Z. Sadeghi, N. Nubah, R. Hossain, D. Soach;   
Writing -- Initial draft: N. Nubah, R. Hossain, J. Metallic, D. Soach, M. Hamdule, J. Raj, N. Ahmadian, S. Serpoosh;  
Writing -- Main manuscript: N. Nubah, R. Hossain, D. Soach, Z. Sadeghi;
Review: Z. Sadeghi, G. Spadon, E. Milios, M. Hamilton;  
Supervision: Z. Sadeghi, G. Spadon, E. Milios; 
Project Administration: Z. Sadeghi, G. Spadon, E. Milios; 
Resources: G. Spadon, E. Milios.
\bibliographystyle{ieeetr}
\bibliography{bib}

\appendices
\section{Additional Results}
\label{app:additional}
\begin{figure*}[!tbp]
\centering
\includegraphics[width=0.88\textwidth]{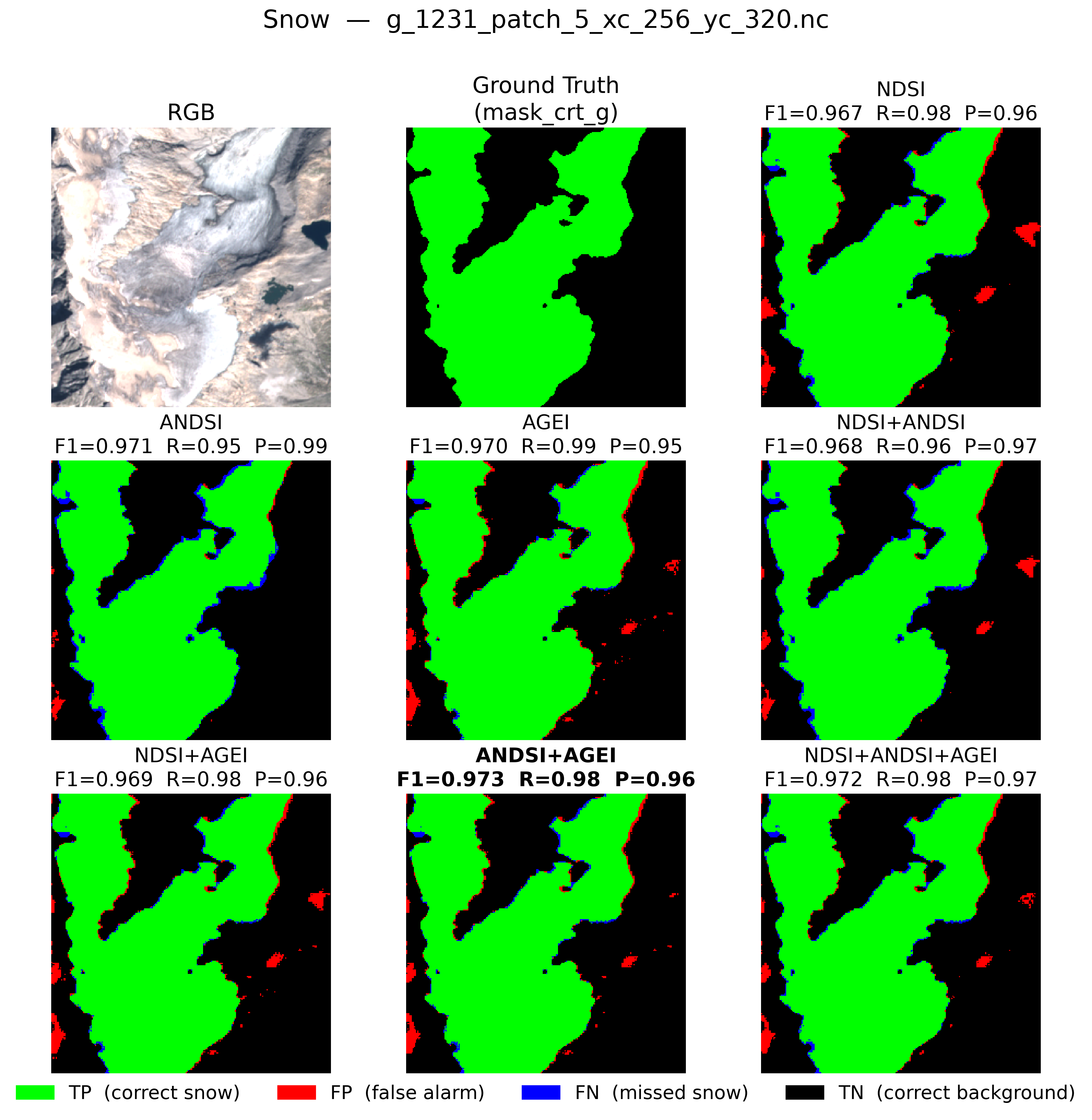}
\caption{Snow: comparison of all index configurations against the DL4GAM expert annotations, with per-panel F1, precision, and recall. Green, red, and blue denote correctly detected, over-detected, and missed pixels.}
\label{fig:indexcompare_snow}
\end{figure*}

\begin{figure*}[!tbp]
\centering
\includegraphics[width=0.88\textwidth]{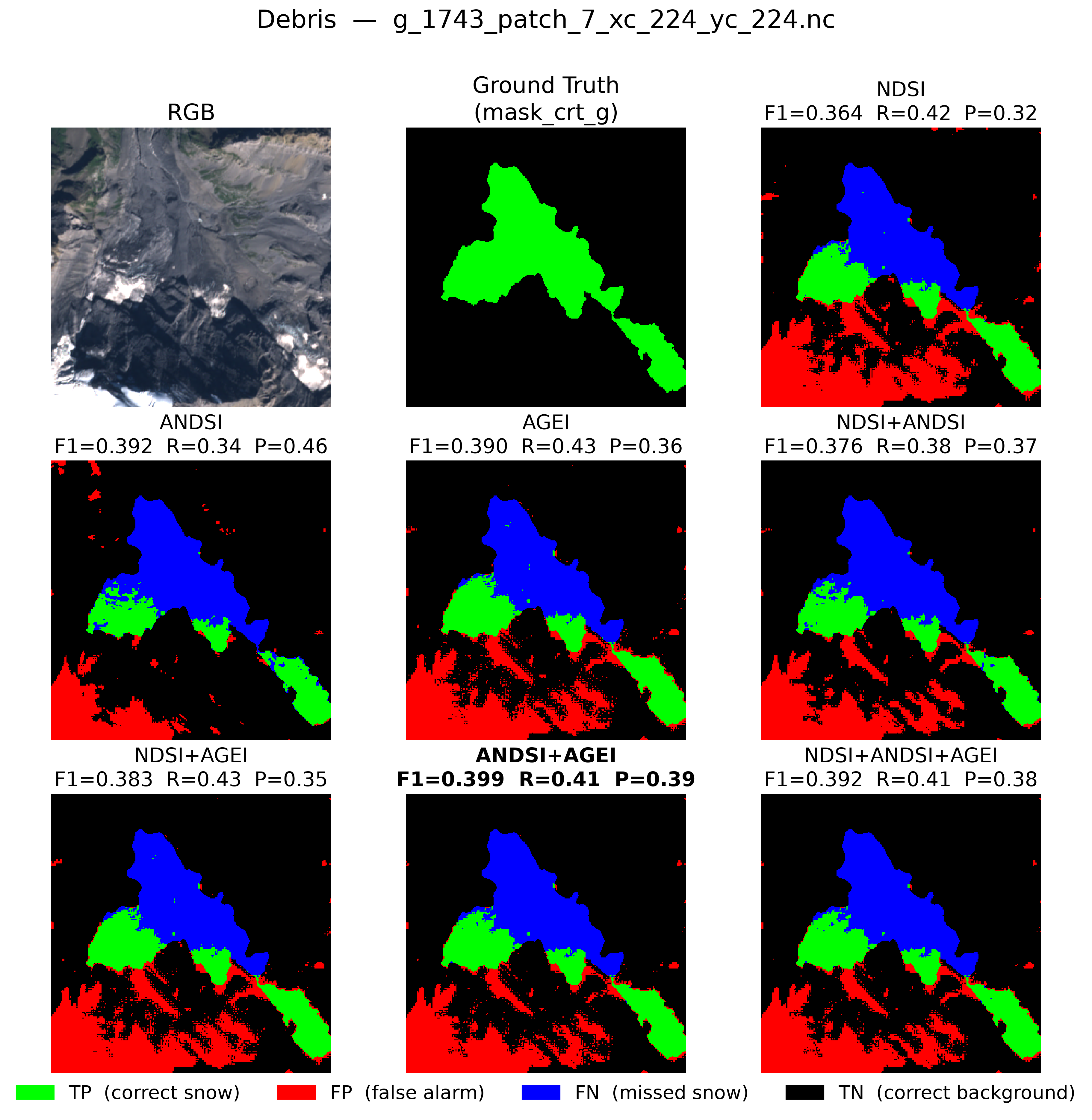}
\caption{Debris: comparison of all index configurations against the DL4GAM expert annotations. ANDSI\,+\,AGEI gives the best balance, reducing false positives versus NDSI while adding NDSI yields no further gain.}
\label{fig:indexcompare_debris}
\end{figure*}

\begin{figure*}[!tbp]
\centering
\includegraphics[width=0.88\textwidth]{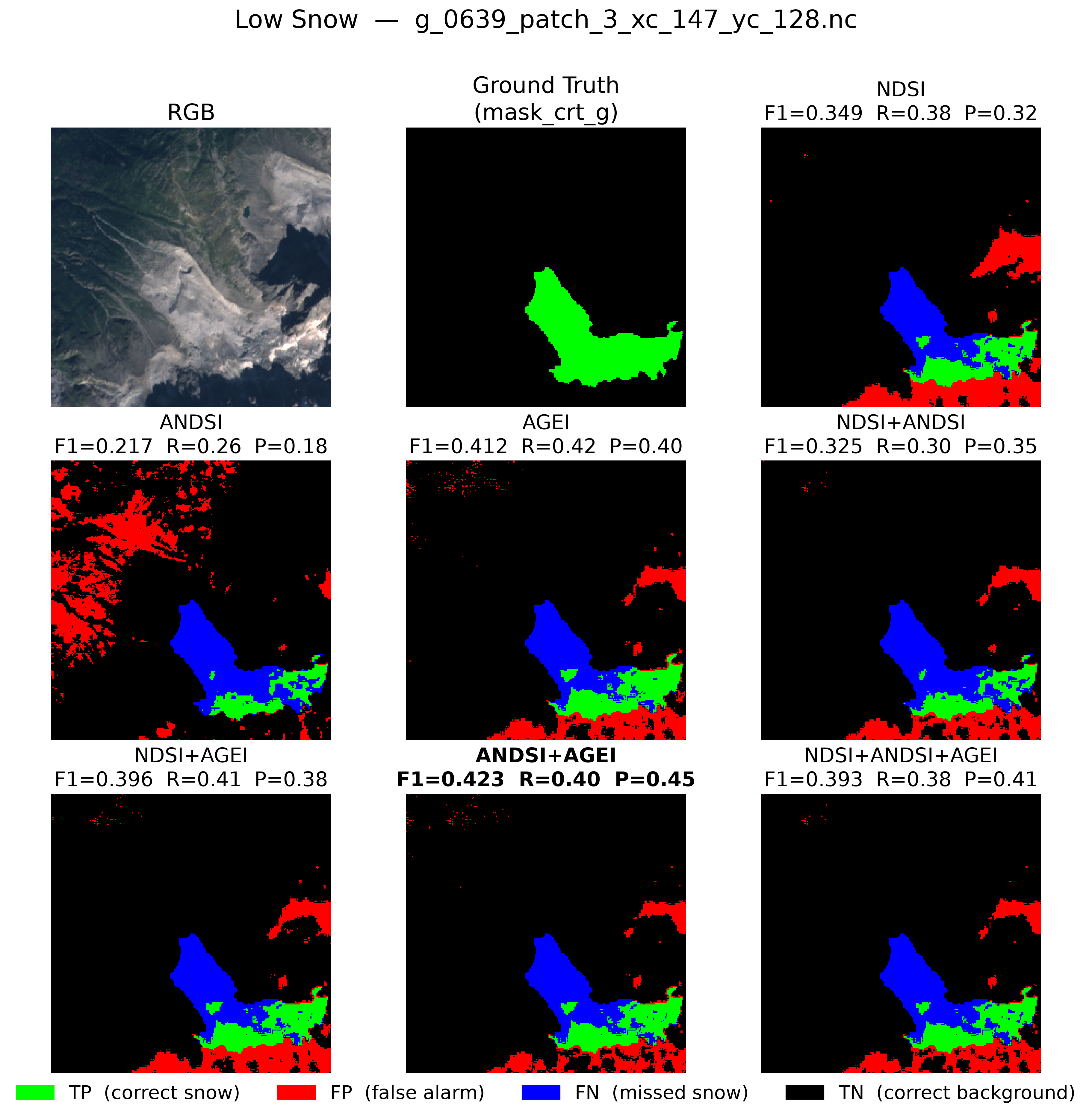}
\caption{Mixed: comparison of all index configurations against the DL4GAM expert annotations.}
\label{fig:indexcompare_mixed}
\end{figure*}

\begin{figure*}[!tbp]
\centering
\includegraphics[width=0.88\textwidth]{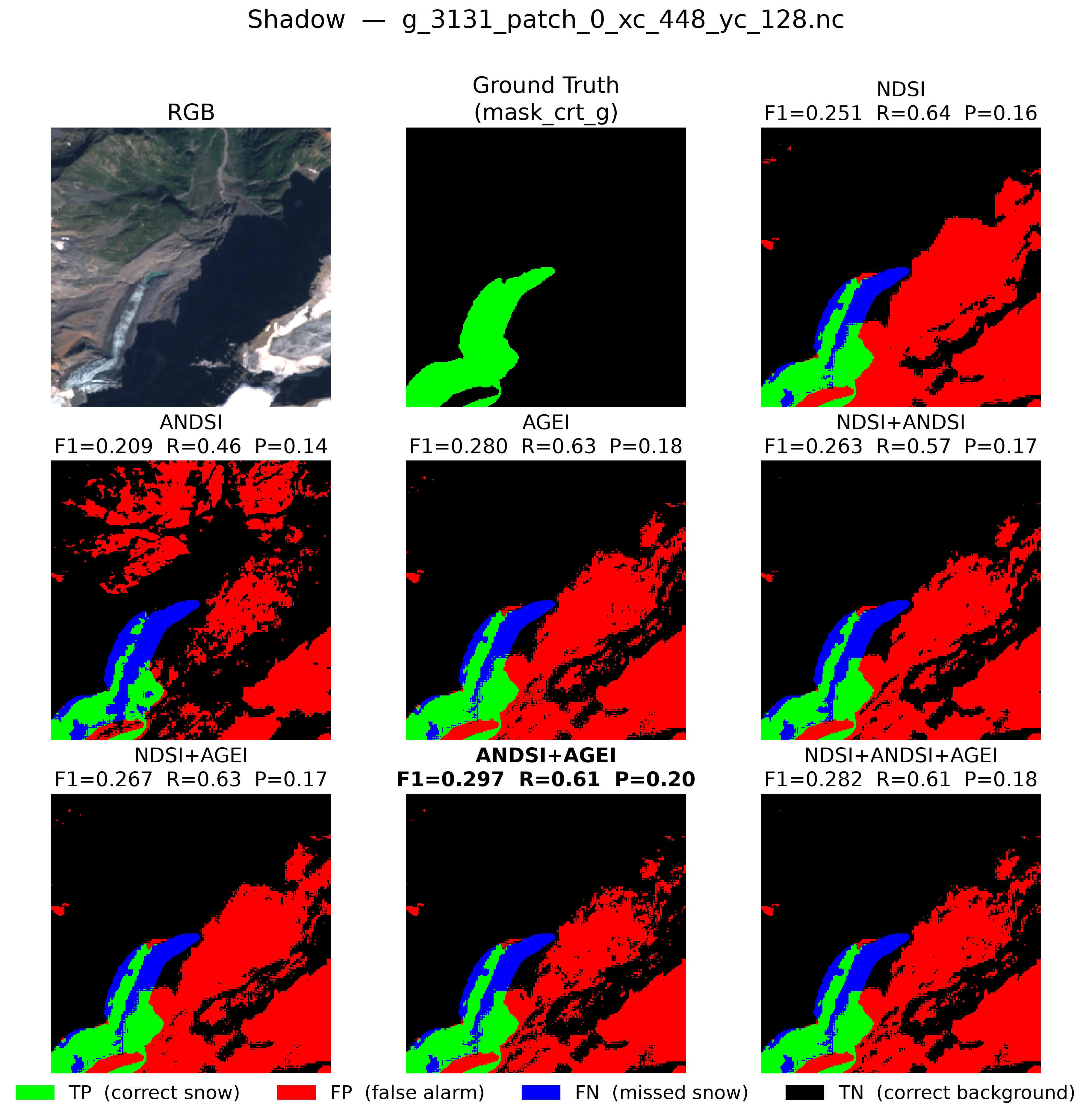}
\caption{Shadow: comparison of all index configurations against the DL4GAM expert annotations.}
\label{fig:indexcompare_shadow}
\end{figure*}

Figs.~\ref{fig:indexcompare_snow}--\ref{fig:indexcompare_shadow} compare all seven index configurations of Section~\ref{subsec:fusion} against the DL4GAM expert annotations on one representative patch per terrain type, with the per-terrain F1 scores summarized in Table~\ref{tab:indexval}.

\begin{table}[!htbp]
\caption{F1 Scores of All Seven EAL Index Configurations on Representative Validation Patches from DL4GAM, by Terrain Type. The best value in each column is in bold, including ties}
\label{tab:indexval}
\centering
\renewcommand{\arraystretch}{1.2}
\begin{tabular}{|l|c|c|c|c|}
\hline
\textbf{Configuration} & \textbf{Snow} & \textbf{Debris} & \textbf{Shadow} & \textbf{Mixed} \\ \hline
NDSI            & \textbf{0.97} & 0.36 & 0.25 & 0.35 \\ \hline
ANDSI           & \textbf{0.97} & 0.39 & 0.21 & 0.22 \\ \hline
AGEI            & \textbf{0.97} & 0.39 & 0.28 & 0.41 \\ \hline
NDSI+ANDSI      & \textbf{0.97} & 0.38 & 0.26 & 0.34 \\ \hline
NDSI+AGEI       & \textbf{0.97} & 0.39 & 0.27 & 0.40 \\ \hline
ANDSI+AGEI      & \textbf{0.97} & \textbf{0.40} & \textbf{0.30} & \textbf{0.43} \\ \hline
NDSI+ANDSI+AGEI & \textbf{0.97} & 0.39 & 0.28 & 0.40 \\ \hline
\end{tabular}
\end{table}

\section{Model Architectures}
\label{app:architectures}

\subsection{U-Net}
The network follows the canonical encoder--decoder design with skip connections. Each stage applies a double-convolution block consisting of two $3\times3$ convolutions, each followed by batch normalization and a ReLU activation. The encoder progressively increases the feature depth through four downsampling stages, each followed by $2\times2$ max pooling; starting from a base width $C$ (a tuned hyperparameter), the stage widths are $C, 2C, 4C, 8C$, leading to a $16C$-channel bottleneck (for $C=64$, this gives 64, 128, 256, 512, and 1024 channels). The decoder mirrors this structure using $2\times2$ transposed convolutions; at each level the upsampled features are concatenated with the corresponding encoder feature maps before a further double convolution. A final $1\times1$ convolution maps the decoder output to a single-channel logit map.

\subsection{SegFormer}
The encoder contains four hierarchical stages with overlapping patch embeddings, embedding dimensions of $(32, 64, 160, 256)$, depths of $(2, 2, 2, 2)$, and attention heads of $(1, 2, 5, 8)$. Efficient self-attention uses spatial-reduction ratios of $(8, 4, 2, 1)$ across the four stages, reducing computation while preserving progressively finer spatial detail. Each transformer block includes efficient self-attention and a Mix-FFN module with depthwise convolution, allowing the model to combine global contextual information with local spatial structure. A lightweight decoder projects each multiscale encoder output to a common 256-dimensional representation, upsamples the features to a common resolution, fuses them, and predicts the final binary mask.

\section{Implementation Details}
\label{app:implementation}

Both models were trained as follows: 50 epochs, batch size 8, AdamW (learning rate $10^{-4}$,
weight decay $10^{-4}$), a cosine learning-rate schedule, an equally weighted sum of binary cross-entropy and soft Dice loss, gradient-norm clipping at 1.0, random seed 42 and no input normalization. Pixels flagged invalid in \texttt{mask\_valid} are excluded from the loss, and the checkpoint with the highest validation Dice is kept. The U-Net uses a base width of 64 (31.0\,M parameters); the SegFormer has 3.7\,M parameters. Splits are made on 30\,km squares of the EPSG:3413 grid, assigned once for all four composites, and every training patch that shares a pixel with a validation or test patch is removed.

\begin{table}[!htbp]
\caption{Landsat~8 Surface Reflectance Bands Used in This Study}
\label{tab:bands}
\centering
\footnotesize
\begin{tabularx}{\columnwidth}{| >{\raggedright\arraybackslash}p{1.6cm} | c | c | >{\raggedright\arraybackslash}X |}
 \hline
 Band & Pixel Size & Wavelength & Description \\
 \hline
 SR\_B4 & 30m & 0.636--0.673 $\mu$m & Band 4 (red) surface reflectance \\
 \hline
 SR\_B3 & 30m & 0.533--0.590 $\mu$m & Band 3 (green) surface reflectance \\
 \hline
 SR\_B2 & 30m & 0.452--0.512 $\mu$m & Band 2 (blue) surface reflectance \\
 \hline
 SR\_B5 & 30m & 0.851--0.879 $\mu$m & Band 5 (near infrared) surface reflectance \\
 \hline
 SR\_B6 & 30m & 1.566--1.651 $\mu$m & Band 6 (shortwave infrared 1) surface reflectance \\
 \hline
 SR\_B7 & 30m & 2.107--2.294 $\mu$m & Band 7 (shortwave infrared 2) surface reflectance \\
 \hline
 QA\_PIXEL & N/A & N/A & Pixel quality attributes generated from the CFMASK algorithm \\
 \hline
\end{tabularx}
\end{table}

\section{Consistency Check on the EAL Pseudo-Labels}
\label{app:ealbaseline}

Before ASFS replaced it, a U-Net was trained against the EAL pseudo-labels of Section~\ref{subsec:fusion}. It is reported here for comparison; the results that describe GG-PILD are those of Section~\ref{subsec:supervised}. The network was trained on the full Greenland collection as a single pooled dataset, with the four year/season groups balanced by undersampling to a common count and partitioned with a fixed random seed (42), stratified by group, holding out $15\%$ as a test set. Because the balanced collection includes the two winter groups, its agreement is an average over subsets whose labels Section~\ref{subsec:winterlimit} shows to be unreliable.

Hyperparameters were selected by three-fold cross-validation on the development set, stratified by
year/season group, over the learning rate ($1\times10^{-4}$, $3\times10^{-4}$), the base width (32, 64) and the optimizer (Adam, AdamW), with batch size 8, 15 epochs per fold and binary cross-entropy loss; the best configuration was retrained for up to 50 epochs with early stopping (patience 6 on validation Dice). The cross-validated grid search selected a learning rate of $1\times10^{-4}$, a base channel width of $C=64$ and the Adam optimizer, reaching its best validation Dice of $0.9248$ at epoch~12. On the held-out test split the model recovered the EAL pseudo-labels with a Dice of $0.9110$, an IoU of $0.8473$ and a pixel accuracy of $0.9603$ (Table~\ref{tab:segperf}).

For transfer to the alpine source, two configurations were compared on the DL4GAM test set (Table~\ref{tab:unet_dl4gam_results}): the full network fine-tuned from the Greenland checkpoint, and the same checkpoint with the encoder frozen so that only the decoder adapted. The frozen-encoder configuration improved every reported metric, indicating that the Greenland-trained encoder transfers to the alpine source and that fine-tuning it on the smaller target set degrades it. These figures measure transfer to DL4GAM and are not comparable with Table~\ref{tab:segperf}.

\begin{table*}[!t] \centering \caption{Supervised Consistency Check Trained Against the EAL Pseudo-Labels, Not the ASFS Labels Distributed with GG-PILD} \label{tab:segperf} \footnotesize \begin{tabular}{llcccccc} \hline \textbf{Model / Training} & \textbf{Test set} & \textbf{Dice} & \textbf{IoU} & \textbf{Prec.} & \textbf{Rec.} & \textbf{Acc.} & \textbf{Loss} \\ \hline U-Net & Greenland & 0.9110 & 0.8473 & N/A & N/A & 0.9603 & 0.1495 \\ \hline \end{tabular} \end{table*}

\begin{table*}[!t] \centering \caption{Transfer of the EAL-Trained U-Net to the DL4GAM Test Set} \label{tab:unet_dl4gam_results} \footnotesize \begin{tabular}{lccccccc} \hline \textbf{Model} & \textbf{Loss} & \textbf{Dice} & \textbf{IoU} & \textbf{Precision} & \textbf{Recall} & \textbf{Specificity} & \textbf{Accuracy} \\ \hline Full fine-tuning & 0.2838 & 0.8924 & 0.8057 & 0.9061 & 0.8790 & 0.9411 & 0.9167 \\ Frozen encoder & 0.0929 & 0.9533 & 0.9107 & 0.9576 & 0.9490 & 0.9728 & 0.9635 \\ \hline \end{tabular} \end{table*}

\end{document}